\documentclass[10pt,twocolumn,letterpaper]{article}

\usepackage[pagenumbers]{cvpr} 

\newcommand{\methodname}{LaGym}
\newcommand{\datasetname}{LaGym-Data}

\definecolor{ourrow}{HTML}{E8F3EC}
\makeatletter
\newcommand{\highlightours}{%
  \rlap{\color{ourrow}%
    \rule[-\dp\@arstrutbox]{\linewidth}{\dimexpr\ht\@arstrutbox+\dp\@arstrutbox\relax}}%
}
\makeatother

 \usepackage{multirow}

\usepackage{placeins}

\definecolor{cvprblue}{rgb}{0.21,0.49,0.74}
\usepackage[pagebackref,breaklinks,colorlinks,allcolors=cvprblue]{hyperref}

\def\confName{CVPR}
\def\confYear{2027}

\usepackage{caption} 
\makeatletter
\renewcommand{\cvprsection}{%
  \@startsection{section}{1}{\z@}%
  {-3pt plus -1pt minus -1pt}%
  {3pt plus 1pt minus 1pt}%
  {\large\bf}%
}
\renewcommand{\cvprsubsection}{%
  \@startsection{subsection}{2}{\z@}%
  {-3pt plus -1pt minus -1pt}%
  {3pt plus 1pt minus 1pt}%
  {\elvbf}%
}
\renewcommand{\cvprsubsubsection}{%
  \@startsection{subsubsection}{3}{\z@}%
  {-3pt plus -1pt minus -1pt}%
  {3pt plus 1pt minus 1pt}%
  {\tenbf}%
}

\title{\methodname{}: Optimizing Autonomous Driving through\\Closed-Loop Interaction with Latent World Models}

\author{
Chengen Xie$^{1,2,3,4,*}$\quad
Haochen Tian$^{2,\dagger}$\quad
Yihong Xu$^{3}$\quad
Alexandre Boulch$^{3}$
\\[0.2em]
Zhenjie Yang$^{2}$\quad
Hongyang Li$^{2}$\quad
Andrei Bursuc$^{3,\dagger}$
\\[0.4em]
{\small
$^1$Shanghai Innovation Institute\quad
$^2$OpenDriveLab at The University of Hong Kong}
\\
{\small
$^3$Valeo.ai, Paris, France\quad
$^4$Shanghai Jiao Tong University}
}

\begin{document}
\raggedbottom
\twocolumn[{%
  \renewcommand{\twocolumn}[1][]{#1}%
  \maketitle
\begin{minipage}{\textwidth}
  \centering
  \includegraphics[width=\textwidth]{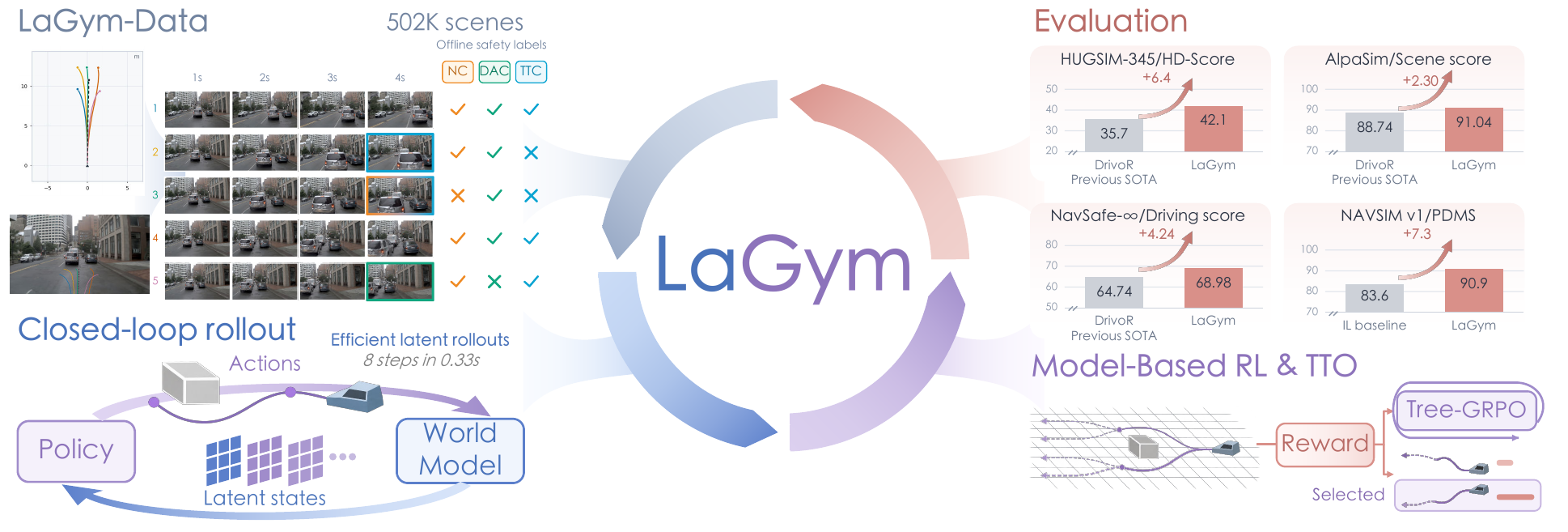}
  \captionsetup{type=figure,hypcap=false}
  \caption[Overview of \methodname{}]{\textbf{Overview of \methodname{}.}
  Efficient latent rollouts with \methodname{} enable closed-loop interaction between an end-to-end policy and a world model, supporting model-based online reinforcement learning with proposed Tree-GRPO and test-time optimization.
  \textbf\datasetname{} provides 502K diverse generated scenes with non-expert ego trajectories and safety supervision for training the world and reward model.
  Evaluations on HUGSIM, AlpaSim, NavSafe-$\infty$ and NAVSIM v1 show improvements over the SOTA methods and baselines.}
  \label{fig:teaser}
\end{minipage}

  \vspace{1em}
}]
\begingroup
\renewcommand{\thefootnote}{\fnsymbol{footnote}}
\footnotetext[1]{%
  \enspace Work done in part during an internship at~valeo.ai.%
}
\footnotetext[2]{%
  \enspace Project leads. Contact:
  \href{mailto:xiechengen@sii.edu.cn}{xiechengen@sii.edu.cn}.%
}
\endgroup
\begin{abstract}
Latent world models offer an efficient way to anticipate the consequences of driving actions.
However, existing methods on real-world driving data use these predictions for planning, without closed-loop interaction for policy learning.
To close this gap, we introduce \textbf{\methodname{}}, the first latent world model framework that supports end-to-end policy learning and closed-loop interaction in real-world driving scenes.
Starting from sensor observations and ego state, an end-to-end policy repeatedly plans from imagined states.
To train the framework, we construct \textbf{\datasetname{}} through targeted trajectory sampling in reconstructed real driving scenes, providing action-conditioned sensor sequences and offline reward supervision.
Latent rollouts avoid image synthesis, enabling efficient model-based RL and test-time optimization (TTO).
Both use learned dynamics and rewards without further simulator interaction or externally computed rewards.
\methodname{} achieves state-of-the-art closed-loop performance with an HD-Score of \textbf{42.1} on HUGSIM and a scene score of \textbf{91.04} on AlpaSim nuPlan.
It also delivers leading safety-critical performance with a driving score of \textbf{68.98} on NavSafe-$\infty$ and competitive open-loop performance with a PDMS of \textbf{90.9} on NAVSIM~v1.
Code is available at \mbox{\url{https://github.com/OpenDriveLab/LaGym}}.
\end{abstract}
    
\section{Introduction}
\label{sec:intro}

World models anticipate the consequences of driving actions, supporting representation learning and trajectory evaluation in autonomous driving~\cite{yang2025resim,min2024driveworld}.
Latent world models provide a promising basis for efficient planning: they predict scene evolution in compact feature spaces without synthesizing future video frames~\cite{hong2026drivefuture}.
Turning these predictions into an environment for policy learning has enabled efficient model-based reinforcement learning (RL) in simulators such as CARLA~\cite{li2024think2drive,yang2025raw2drive}.

Nevertheless, existing approaches on real driving data primarily use predicted futures for representation learning, trajectory generation, or candidate evaluation~\cite{li2025law,hong2026drivefuture,li2025wote}.
These formulations lack closed-loop interaction between the policy and the world model, in which predicted states serve as inputs to subsequent policy decisions.
This interaction enables the policy to learn through multi-step rollouts within the model.

To close this loop, we introduce \textbf{\methodname{}}, the first latent world model framework that supports end-to-end policy learning and closed-loop interaction in real-world driving scenes.
Starting from sensor observations and ego state, the policy plans over $N$ stages, using world-model predictions to select subsequent trajectory segments.
A learned reward model evaluates the imagined outcomes.
Together, these models support closed-loop planning and policy optimization without privileged scene-state inputs or a privileged teacher world model.

Training this framework requires diverse action-conditioned data to learn reliable dynamics and rewards.
However, recorded driving datasets such as \textit{navtrain}~\cite{dauner2024navsim} provide limited coverage of alternative and rule-violating trajectories.
To address this limitation, we render sensor sequences along sampled non-expert ego trajectories using a 3D Gaussian-based driving simulator, World Engine~\cite{worldengine2026}.
This yields \textbf{\datasetname{}}, a dataset of 502,541 rendered driving scenes derived from \textit{navtrain}.

Using this learned environment, \methodname{} supports policy improvement during training and trajectory optimization at test time.
By predicting latent states without image synthesis, the framework reduces the cost of the repeated rollouts needed for policy learning and search.
For model-based RL, Tree-GRPO optimizes a supervised policy through branching rollouts and learned rewards.
For test-time optimization (TTO), the same environment supports multi-stage candidate expansion and reward-guided trajectory selection with a fixed policy.
Both use frozen world and reward models, without further simulator interaction or externally computed rewards.
Our contributions are fourfold:

\begin{itemize}
    \item We propose \textbf{\methodname{}}, 
    the first latent world model framework that supports end-to-end policy learning and closed-loop interaction in real-world driving scenes.
    \item We construct \textbf{\datasetname{}} through targeted trajectory sampling, capturing diverse scene changes with aligned sensor sequences and offline rewards.
    \item Using efficient latent rollouts and predicted rewards, we train an end-to-end driving policy with model-based RL and further improve its performance through TTO.
    \item We achieve state-of-the-art closed-loop results on HUGSIM (\textbf{42.1} HD-Score) and AlpaSim nuPlan (\textbf{91.04} scene score), leading safety-critical results on NavSafe-$\infty$ (\textbf{68.98} driving score), and competitive open-loop results on NAVSIM~v1 (\textbf{90.9} PDMS).
\end{itemize}

\begin{figure*}[!t]
  \centering
  \includegraphics[width=\textwidth]{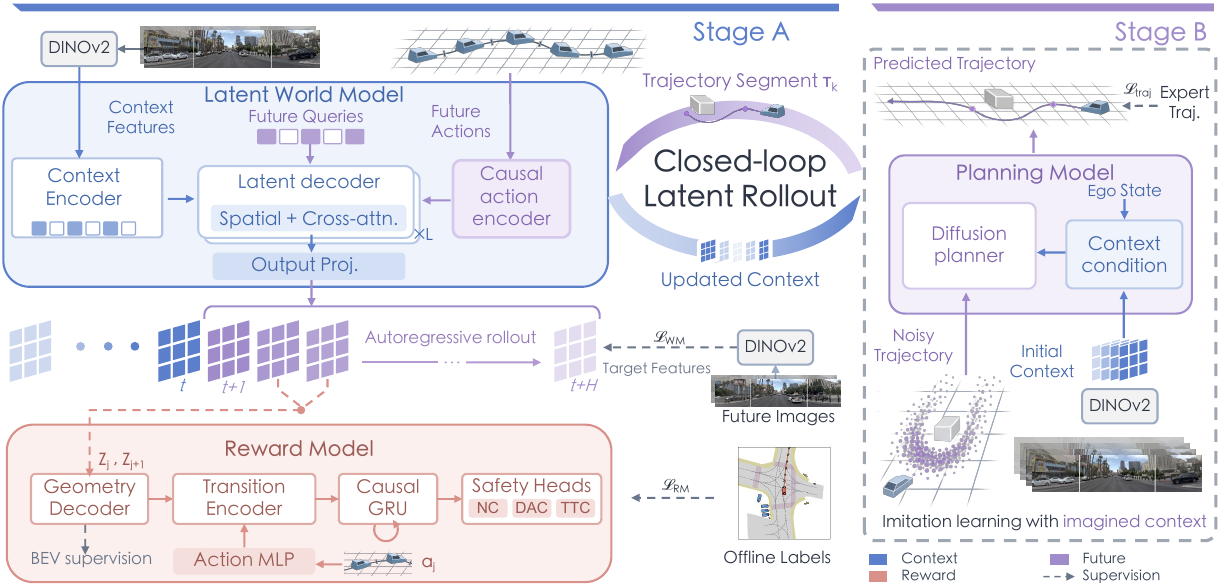}
  \caption[Closed-loop latent imagination and reward learning]{\textbf{Architecture of \methodname{}.}
  Stage A (left): the world model and reward model are jointly trained on the same dataset. Feature-prediction, BEV semantic, and offline PDM safety targets supervise latent dynamics, geometry, and per-step NC, DAC, and TTC predictions, respectively.
  Stage B (right): with both models fixed, a diffusion policy learns to predict trajectory segments from latent context and ego state. Predicted contexts feed subsequent policy decisions, forming closed-loop imagination over $N$ stages; segments are transformed and concatenated into a complete trajectory.
  }
  \label{fig:model_architecture}
\end{figure*}

\section{Related Work}
\label{sec:related_work}

\subsection{World Models for End-to-End Driving}
\label{sec:related_world_models}
World models support driving decisions by predicting future scenes in visual or geometric representations.
Epona~\cite{zhang2025epona} combines autoregressive video generation with trajectory prediction.
Drive-WM~\cite{Wang_2024_CVPR} generates action-conditioned multiview futures and selects trajectories using image-based rewards.
OccWorld~\cite{zheng2024occworld} captures geometric and semantic scene evolution by jointly predicting future occupancy and ego motion.

A complementary line integrates compact scene representations into planning.
LAW~\cite{li2025law} learns predictive representations through action-conditioned latent prediction, while World4Drive~\cite{zheng2025world4drive} uses intention-conditioned latent futures to guide planning.
DriveFuture~\cite{hong2026drivefuture} directly conditions trajectory generation on predicted future latents, and WoTE~\cite{li2025wote} evaluates candidate trajectories using predicted BEV states.
\methodname{} uses predicted latent states to connect successive policy decisions, forming an interactive planning environment for search and policy learning.

\subsection{Reinforcement Learning for Driving}
\label{sec:related_rl}
Dreamer~\cite{hafner2020dream} learns policies from observations by optimizing behavior through imagination in a learned latent world model.
This paradigm has enabled efficient policy learning in driving simulators such as CARLA.
Think2Drive~\cite{li2024think2drive} learns policies through latent imagination from privileged observations, while Raw2Drive~\cite{yang2025raw2drive} trains sensor-based policies with guidance from a privileged world model.
Beyond CARLA, RAD~\cite{gao2026rad} trains policies through interaction with 3D Gaussian reconstructions, combining reinforcement learning with imitation regularization.

On real-world driving datasets, DiffusionDriveV2~\cite{zou2025diffusiondrivev2} adapts GRPO to anchored diffusion planning, while ReCogDrive~\cite{li2026recogdrive} applies group-relative optimization to a diffusion policy.
Their policy updates use trajectory rewards computed by an external driving simulator from recorded scene information.
DreamerAD~\cite{yang2026dreamerad} combines candidate-conditioned latent rollouts with learned dense rewards, aggregating these rewards for GRPO-based policy optimization.
Its world model evaluates complete trajectory candidates generated before the rollout.
\methodname{} instead generates successive trajectory segments from imagined states, enabling policy learning through closed-loop interaction.

\section{Method}
\label{sec:method}

\methodname{} couples an end-to-end driving policy with a latent world model in a closed loop, using predicted states for subsequent policy decisions (\cref{fig:model_architecture}).
We first describe dataset construction (Sec.~\ref{sec:method_data}) and model architecture (Sec.~\ref{sec:method_architecture}).
We then explain how the learned dynamics and rewards support test-time optimization (TTO; Sec.~\ref{sec:method_search}) and model-based reinforcement learning (RL; Sec.~\ref{sec:method_rl}).

\subsection{Dataset Construction and Sampling}
\label{sec:method_data}
\begin{figure}[t]
  \centering
  \includegraphics[width=0.8\linewidth]{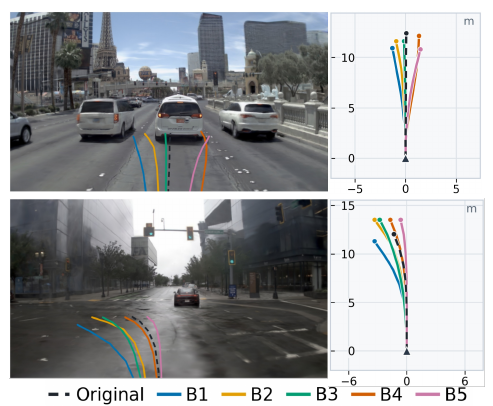}
  \caption[Dataset sampling]{\textbf{Ego-trajectory sampling.} Two driving scenes with the original trajectory (dashed) and five sampled branches (B1--B5), shown in the front view and bird's-eye view.}
  \label{fig:dataset_sampling}
\end{figure}

Existing real-world driving datasets record observations along executed ego trajectories, but do not capture how the same scenes would evolve under alternative actions.
Rule-violating behavior is also sparsely represented, limiting supervision for safety rewards.
We therefore construct \textbf{\datasetname{}} by rendering multiple futures from shared observation histories using the simulation engine of World Engine~\cite{worldengine2026}.
Our sampling strategy balances behavioral diversity and proximity to recorded driving, exposing the models to distinct action outcomes while keeping deviations controlled (\cref{fig:dataset_sampling}).
For each \textit{navtrain} scene, we retain a shared observation history and select five alternative ego trajectories from a trajectory vocabulary.
We bound and scale candidates' lateral, heading, and longitudinal deviations from the recorded trajectory, then retain distinct branches to vary path and progress without excessive departures from recorded motion.

Executing these branches in reconstructed scenes provides aligned camera observations, ego states, and actions for learning action-conditioned dynamics.
The resulting dataset comprises 502,541 rendered driving scenes, including both compliant and rule-violating trajectories: 12.42\% violate no at-fault collisions (NC), and 21.64\% violate drivable area compliance (DAC).
Offline safety targets are computed through PDM-based evaluation of the recorded branch trajectories and scene annotations.

\subsection{Latent World Model for Closed-Loop Planning}
\label{sec:method_architecture}
\label{sec:method_rollout}

\paragraph{Stage A: joint world-model and reward learning.}
We jointly learn latent dynamics and rewards from the trajectory-conditioned sensor sequences in \datasetname{} (\cref{fig:model_architecture}).
Inspired by DINO-WM~\cite{zhou2025dinowm}, we use a frozen DINOv2 encoder~\cite{oquab2023dinov2} to encode each of the three camera images independently, retaining per-camera patch features $z_t=E(o_t)$ throughout latent rollout.
The context encoder alternates spatiotemporal self-attention within each camera with cross-view attention at each time step.
A causal action encoder embeds ego-motion increments with masked self-attention to condition learned future patch queries.
The latent decoder alternates spatial self-attention among queries within each camera frame with cross-attention to the encoded history; an output projection maps the predictions back to DINO feature space.
Given history $Z_t=(z_{t-H+1},\ldots,z_t)$ and action $a_t$, each prediction updates the sliding context for autoregressive rollout:
\begin{equation}
  \hat z_{t+1}=F_\phi(Z_t,a_t),\qquad
  Z_{t+1}=\operatorname{shift}(Z_t,\hat z_{t+1}).
  \label{eq:latent_transition}
\end{equation}

Here, $F_\phi$ denotes the latent world model parameterized by $\phi$, and $\operatorname{shift}$ removes the oldest latent state and appends the new prediction. For reward prediction, a geometry decoder maps visual patch features to BEV features using camera calibration.
A transition encoder combines consecutive BEV states and their difference with action embeddings from an MLP.
A causal GRU integrates these transitions over time, and safety heads predict per-step scores $\hat q_t^m$ for $m\in\{\mathrm{NC},\mathrm{DAC},\mathrm{TTC}\}$.
Joint training combines future-feature, safety, and BEV supervision on the same sequences.
The reward model learns from both observed and model-predicted transitions to score imagined outcomes.

\paragraph{Stage B: planning through imagined states.}
With the world and reward models frozen, we reuse the context encoder for observed or imagined latent histories.
The context-conditioning module compresses its output into scene tokens and appends an ego-state embedding.
A Transformer-based diffusion planner~\cite{chi2025diffusion} denoises noisy waypoint tokens through self-attention and cross-attention to this context.
At stage $k$, the policy $\pi_\theta$ generates a trajectory segment $\tau_k$ from latent history $Z_k$ and ego state $e_k$; the world model then rolls forward to provide the next planning context:
\begin{equation}
  \tau_k \sim \pi_\theta(\cdot \mid Z_k,e_k),\;
  (Z_{k+1},e_{k+1}) = \mathcal F_\phi(Z_k,e_k,\tau_k).
  \label{eq:planning_interaction}
\end{equation}
Here, $\mathcal F_\phi$ combines latent prediction with ego-state updates.
Repeating this interaction over $N$ stages yields $\tau=\tau_1\oplus\cdots\oplus\tau_N$, with segments expressed in a common frame before concatenation.
We initialize the policy by imitation learning, denoising expert trajectory segments under observed and imagined contexts.
The same interaction then supports model-based RL and TTO, as described below.


\begin{table*}[!tbp]
  \centering
  \caption[HUGSIM main results]{\textbf{Closed-loop results on HUGSIM~\cite{zhou2025hugsim}.}
    Scores are scaled by 100. RC: route completion; E/M/H/X: Easy/Medium/Hard/Extreme; Avg.: overall score.
    $\dagger$: results from the original papers.
    Bold marks the best result per column within each scenario-count group.}
  \label{tab:hugsim_main}
  \begingroup
  \small
  \setlength{\tabcolsep}{2.5pt}
  \renewcommand{\arraystretch}{1.0}
  \resizebox{0.95\textwidth}{!}{%
  \begin{tabular*}{\textwidth}{@{\extracolsep{\fill}}lc*{10}{c}@{}}
    \toprule
    \multirow{2}{*}{Method} & \multirow{2}{*}{\# Scenarios}
      & \multicolumn{5}{c}{RC$\uparrow$}
      & \multicolumn{5}{c}{HD-Score$\uparrow$} \\
    \cmidrule(lr){3-7}\cmidrule(lr){8-12}
      & & E & M & H & X & Avg. & E & M & H & X & Avg. \\
    \midrule
    VAD~\cite{jiang2023vad} & 345 & 51.3 & 31.1 & 25.3 & 26.5 & 31.4 & 36.3 & 9.5 & 8.0 & 11.5 & 13.4 \\
    LTF~\cite{chitta2023transfuser} & 345 & 67.8 & 35.1 & 26.2 & 40.5 & 38.9 & 58.9 & 18.0 & 9.8 & 25.9 & 23.7 \\
    HAD-L$^\dagger$~\cite{yao2026had} & 345 & 76.9 & 49.3 & \textbf{36.4} & 39.1 & 47.5 & 65.9 & 31.4 & 18.0 & 22.5 & 30.8 \\
    UniAD~\cite{hu2023uniad} & 345 & 78.4 & 60.5 & 33.6 & 17.8 & 45.9 & 64.9 & 45.8 & 20.6 & 6.6 & 32.7 \\
    ZTRS~\cite{li2025ztrs} & 345 & 74.8 & 46.1 & 31.6 & 20.0 & 42.0 & 66.9 & 37.9 & 21.1 & 9.8 & 32.9 \\
    DrivoR~\cite{kirby2026driving} & 345 & 80.9 & 50.5 & 33.8 & \textbf{47.1} & 49.8 & 73.3 & 34.6 & 18.8 & \textbf{32.5} & 35.7 \\
    GigaPixel$^\dagger$~\cite{rowe2026gigapixel} & 345 & 78.6 & 60.7 & 32.7 & 35.4 & 50.1 & 67.4 & 51.9 & 19.1 & 21.6 & 38.5 \\
    DriveZero$^\dagger$~\cite{he2026drivezero} & 345 & 85.5 & 63.7& 31.7& 43.3& \textbf{53.9} &78.5 &47.2& 16.0& 28.7 &39.4  \\
    \highlightours\textbf{\methodname{}(Ours)} & 345 & \textbf{86.9} & \textbf{68.0} & 35.8 & 27.4 & 52.8 & \textbf{79.7} & \textbf{56.4} & \textbf{24.1} & 17.1 & \textbf{42.1} \\
    \midrule
    Epona~\cite{zhang2025epona} & 436 & 71.7 & 36.7 & 29.5 & 29.9 & 39.9 & 59.6 & 23.7 & 16.8 & \textbf{19.3} & 27.7 \\
    Latent-WAM$^\dagger$~\cite{wang2026latentwam} & 436 & 84.2 & 42.5 & 30.6 & \textbf{35.5} & 45.9 & 72.5 & 24.0 & 12.2 & 18.1 & 28.9 \\
    DreamerAD~\cite{yang2026dreamerad} & 436 & 74.4 & 51.1 & 29.4 & 24.1 & 44.2 & 64.1 & 38.8 & 15.6 & 11.3 & 31.9 \\
    \highlightours\textbf{\methodname{}(Ours)} & 436 & \textbf{87.1} & \textbf{64.7} & \textbf{34.9} & 19.0 & \textbf{51.4} & \textbf{80.0} & \textbf{51.9} & \textbf{24.2} & 8.5 & \textbf{40.7} \\
    \bottomrule
  \end{tabular*}%
  }
  \endgroup
\end{table*}

\begin{table*}[t]
  \centering
  \caption[AlpaSim nuPlan main results]{\textbf{Closed-loop results on AlpaSim nuPlan~\cite{nvidia2025alpasim}.}
    Score and Progress are scaled by 100; event rates are percentages.
    km/inf.: kilometers per at-fault infraction; Coll.: at-fault collision rate.
    Evaluation includes the lateral-corridor fix.
    SimScale rows use its checkpoints~\cite{tian2026simscale}; $\dagger$: three-seed mean reported by \href{https://github.com/kesai-labs/py123d_garage}{py123d\_garage}.
    Bold marks the best result per column.}
  \label{tab:alpasim_nuplan}
  \small
  \setlength{\tabcolsep}{8pt}
  \renewcommand{\arraystretch}{1.0}
  \resizebox{0.95\textwidth}{!}{%
  \begin{tabular*}{\textwidth}{@{\extracolsep{\fill}}l*{6}{c}@{}}
    \toprule
    Method & Score $\uparrow$ & km/inf. $\uparrow$ & Coll. $\downarrow$ & Off-road $\downarrow$ & Corridor $\downarrow$ & Progress $\uparrow$ \\
    \midrule
    Go straight & 53.97 & 0.12 & 5.02\% & 16.54\% & 13.08\% & 70.41 \\
    SimScale-DiffusionDrive~\cite{liao2025diffusiondrive} & 80.29 & 0.21 & 1.36\% & 10.17\% & 5.15\% & 82.60 \\
    SimScale-LTF~\cite{chitta2023transfuser} & 82.80 & 0.26 & 1.36\% & 8.20\% & 4.68\% & 83.56 \\

    DrivoR~\cite{kirby2026driving} & 88.74 & 0.53 & 1.69\% & 3.80\% & 1.90\% & \textbf{89.55} \\
    SimScale-GTRS-Dense~\cite{li2025gtrs} & 89.37 & 0.38 & 0.95\% & \textbf{3.12\%} & 1.90\% & 82.72 \\
    TransFuser (py123d)~\cite{dauner2026py123d,nguyen2026lead}$^\dagger$ & 90.3 & \textbf{0.72} & \textbf{0.5\%} & 3.3\% & \textbf{0.8\%} & 79.6 \\
    \midrule
    \highlightours\textbf{\methodname{} (Ours)} & \textbf{91.04} & 0.44 & 1.29\% & 4.75\% & 1.56\% & 86.38 \\
    \bottomrule
  \end{tabular*}%
  }
\end{table*}

\subsection{Test-Time Optimization}
\label{sec:method_search}
\begin{figure}[!tbp]
  \centering
  \includegraphics[width=\columnwidth]{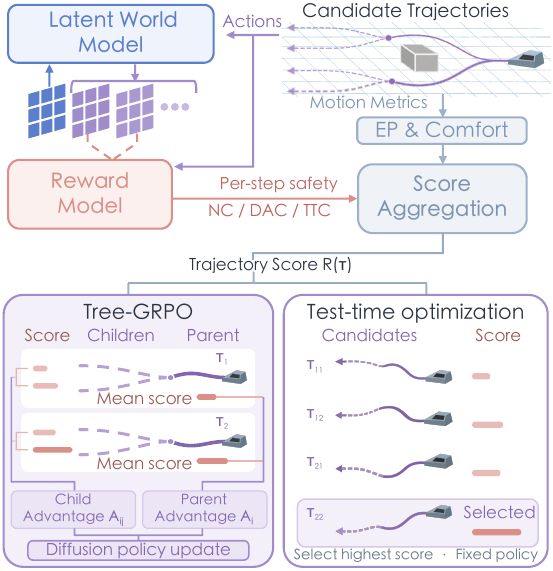}
  \caption[Test-time optimization and Tree-GRPO]{\textbf{Shared trajectory evaluation for TTO and Tree-GRPO.}
  Candidate scores combine predicted safety from latent rollouts with motion-based progress and comfort.
  TTO selects a trajectory with fixed parameters, while Tree-GRPO updates the policy using parent and child advantages.}
  \label{fig:reward_search}
  \label{fig:tree_grpo}
\end{figure}

TTO searches trajectory candidates with all model parameters fixed (\cref{fig:reward_search}).
The world model rolls out candidate segments from the observed context, and the policy generates continuations from imagined states.
Branching and pruning limit the complete paths retained for scoring.
Two 2\,s decision stages ($N=2$) form each 4\,s trajectory.

Each complete candidate receives a separate scoring rollout from the initial context.
A scene-independent ego-dynamics model maps reference poses to executed ego motion, which conditions the latent rollout and recurrent reward model.
We aggregate each learned safety component conservatively as $q_m(\tau)=\min_t\hat q_t^m$ and combine it with trajectory-derived progress $p(\tau)$ and comfort $c(\tau)$:
\begin{equation}
  \scalebox{0.95}[1]{
    $\displaystyle
    R(\tau)=q_{\mathrm{NC}}q_{\mathrm{DAC}}
    \frac{w_{\mathrm{EP}}p(\tau)+w_{\mathrm{TTC}}q_{\mathrm{TTC}}+w_{\mathrm C}c(\tau)}
         {w_{\mathrm{EP}}+w_{\mathrm{TTC}}+w_{\mathrm C}}.$
  }
  \label{eq:trajectory_reward}
\end{equation}
Progress is normalized relative to an unguided reference trajectory, and comfort is computed from ego kinematics.
Scene-dependent safety feedback comes from the learned model without online ground-truth rewards.
TTO selects $\tau^\star=\arg\max_{\tau\in\mathcal T}R(\tau)$ from the retained candidate set~$\mathcal T$.

\subsection{Model-Based Reinforcement Learning}
\label{sec:method_rl}
We introduce \emph{Tree-GRPO}, extending group-relative policy optimization~\cite{shao2024deepseekmath} to the branching structure of closed-loop imagination.
Starting from the supervised policy, we keep the world and reward models frozen and sample $K_1$ first-stage segments, each followed by $K_2$ continuations from its imagined context.
Each complete trajectory $\tau_{ij}=\tau_i^{(1)}\oplus\tau_{ij}^{(2)}$ receives $r_{ij}=R(\tau_{ij})$ using \cref{eq:trajectory_reward}.

Credit assignment follows the decision tree in \cref{fig:tree_grpo}.
An initial segment is evaluated by its mean continuation reward, while a continuation is compared with siblings sharing the same parent:
{\small
\setlength{\thickmuskip}{2mu}
\setlength{\medmuskip}{2mu}
\begin{equation}
  V_i=\frac{\sum_j r_{ij}}{K_2},\;
  A_i^{(1)}=\frac{V_i-\operatorname{mean}_l V_l}{\operatorname{std}_l V_l+\epsilon},\;
  A_{ij}^{(2)}=\frac{r_{ij}-V_i}{\operatorname{std}_j r_{ij}+\epsilon}.
  \label{eq:tree_advantages}
\end{equation}
}
The parent advantage favors actions admitting good continuations; the child advantage improves choices within a given imagined state.
Groups with negligible reward variance receive zero advantage, and no learned value function is required.

We optimize the diffusion policy through its reverse-denoising transitions~\cite{ren2025diffusion}.
For a stored transition sampled by $\theta_{\mathrm{old}}$, let $\rho_\theta=\exp(\ell_\theta-\ell_{\theta_{\mathrm{old}}})$, where $\ell$ is a stabilized, dimension-normalized Gaussian transition log-likelihood.
The clipped objective is
\begin{equation}
  \mathcal L_{\mathrm{clip}}(A)=-\mathbb E\!\left[
  \min\!\left(\rho_\theta A,
  \operatorname{clip}(\rho_\theta,1-\delta,1+\delta)A\right)\right].
  \label{eq:clipped_policy_loss}
\end{equation}
Both stages update the shared policy, with a KL penalty to a frozen copy of the supervised policy:
\begin{equation}
  \mathcal L_{\mathrm{RL}}
  =\lambda_1\mathcal L_{\mathrm{clip}}(A^{(1)})
  +\lambda_2\mathcal L_{\mathrm{clip}}(A^{(2)})
  +\beta\mathcal L_{\mathrm{KL}}.
  \label{eq:tree_grpo_objective}
\end{equation}
The stage losses are averaged separately, and $\mathcal L_{\mathrm{KL}}$ compares the policies' Gaussian denoising transitions.

\section{Experiments}
\label{sec:experiments}


\begin{table*}[t]
  \centering
  \caption[NavSafe main results]{\textbf{Closed-loop results on NavSafe-$\infty$~\cite{bao2026navsafe}.}
    DS: driving score; SR: success rate; DE: speed relative to surrounding traffic.
    TC/VRUC/TV/TI denote traffic crashes, vulnerable road users, traffic violations, and traffic incidents; their success rates average over event types.
    All metrics except DS are percentages.
    Baselines are three-seed leaderboard means; \methodname{} is a single run.
    Bold marks the best learned-policy result per $\uparrow$ column; reference rows are excluded.}
  \label{tab:navsafe}
  \small
  \setlength{\tabcolsep}{4pt}
  \renewcommand{\arraystretch}{1.0}
  \resizebox{0.95\textwidth}{!}{%
  \begin{tabular*}{\textwidth}{@{\extracolsep{\fill}}l*{8}{c}@{}}
    \toprule
    Method & DS $\uparrow$ & SR $\uparrow$ & DE & Comfort $\uparrow$ & TC $\uparrow$ & VRUC $\uparrow$ & TV $\uparrow$ & TI $\uparrow$ \\
    \midrule
    \textcolor{gray}{Human driver (reference)} & \textcolor{gray}{100.00} & \textcolor{gray}{100.00} & \textcolor{gray}{316.52} & \textcolor{gray}{75.15} & \textcolor{gray}{100.00} & \textcolor{gray}{100.00} & \textcolor{gray}{100.00} & \textcolor{gray}{100.00} \\
    \textcolor{gray}{PDM-Closed~\cite{dauner2023parting} (privileged)} & \textcolor{gray}{90.17} & \textcolor{gray}{81.31} & \textcolor{gray}{305.27} & \textcolor{gray}{82.49} & \textcolor{gray}{88.67} & \textcolor{gray}{72.50} & \textcolor{gray}{84.24} & \textcolor{gray}{57.78} \\
    \midrule
    DiffusionDrive~\cite{liao2025diffusiondrive} & 44.77 & 20.95 & 165.08 & 97.68 & 21.33 & 11.67 & 23.64 & 22.22 \\
    DiffusionDrive + BeyondDrive~\cite{wang2026beyond} & 46.61 & 21.79 & 172.79 & 97.24 & 22.67 & 10.00 & 25.15 & 22.22 \\
    RAP~\cite{feng2026rap} & 47.70 & 27.26 & 220.78 & 48.38 & 32.33 & 14.17 & 28.79 & 22.22 \\
    AutoVLA~\cite{zhou2025autovla} & 51.05 & 29.52 & 186.02 & 65.37 & 33.00 & 15.00 & 29.70 & 36.67 \\
    LTF~\cite{chitta2023transfuser} & 53.04 & 27.74 & 163.71 & \textbf{97.81} & 31.67 & 25.00 & 28.48 & 15.56 \\
    ReCogDrive~\cite{li2026recogdrive} & 53.64 & 30.95 & 173.96 & 85.10 & 35.33 & 18.33 & 32.42 & 27.78 \\
    GTRS-Dense-V2-99~\cite{li2025gtrs} & 64.27 & 49.52 & 163.88 & 95.90 & 52.00 & 40.00 & 54.24 & 36.67 \\
    DrivoR~\cite{kirby2026driving} & 64.74 & \textbf{50.71} & 188.02 & 87.92 & \textbf{58.67} & 31.67 & 52.42 & \textbf{43.33} \\
    SparseDriveV2~\cite{sun2026sparsedrivev2} & 65.26 & 48.81 & 167.99 & 93.41 & 54.00 & \textbf{43.33} & 48.18 & 41.11 \\
    \midrule
    \highlightours\textbf{\methodname{} (Ours)} & \textbf{68.98} & \textbf{50.71} & 176.11 & 95.65 & 55.00 & 37.50 & \textbf{55.45} & 36.67 \\
    \bottomrule
  \end{tabular*}%
  }
\end{table*}

\subsection{Experimental Setup}
\label{sec:experiments_setup}

\noindent\textbf{Implementation Details.}
In Stage A, we jointly train the world model and reward model for 30 epochs on \datasetname{}, comprising 502,541 scenes generated from \textit{navtrain} using World Engine. We use a batch size of 128 throughout training.
In Stage B, both models remain frozen while we initialize the policy with 80 epochs of imitation learning on the 103,288 \textit{navtrain} samples.
We then perform 12,000 steps of model-based RL, starting imagined rollouts from observations in the same training set and using learned rewards for policy updates.
The RL rollout tree expands eight candidates for the first 2\,s segment and four continuations per candidate for the second, yielding $8\times4=32$ complete 4\,s trajectories.

\noindent\textbf{Benchmarks and Metrics.}
We evaluate closed-loop driving on HUGSIM, AlpaSim nuPlan, and NavSafe-$\infty$, and non-reactive planning on NAVSIM v1.
For HUGSIM~\cite{zhou2025hugsim}, we follow DrivoR's simulator fixes and settings~\cite{kirby2026driving} and report zero-shot route completion (RC) and HD-Score on 345 and 436 scenarios, with equal scenario weights within each difficulty and over each set.
AlpaSim's nuPlan track~\cite{nvidia2025alpasim,karnchanachari2024towards} evaluates 1,485 reconstructed \textit{navtest} scenes using scene score, kilometers per at-fault infraction, violation rates, and route progress.
NavSafe-$\infty$~\cite{bao2026navsafe} covers 280 safety-critical scenarios across 28 event types; we report driving score (DS), success rate (SR), driving efficiency (DE), comfort, and category-level success rates.
NAVSIM v1~\cite{dauner2024navsim} evaluates 4\,s trajectories on 12,146 \textit{navtest} samples using PDM Score (PDMS) and its components: no at-fault collisions (NC), drivable area compliance (DAC), time-to-collision (TTC), comfort, and ego progress (EP).

\subsection{Main Results}
\label{sec:experiments_results}
\paragraph{State-of-the-art zero-shot closed-loop driving on HUGSIM.}
\methodname{} achieves state-of-the-art HD-Scores on both HUGSIM evaluation sets in a zero-shot setting (Table~\ref{tab:hugsim_main}).
On the 345-scenario set, it reaches an HD-Score of \textbf{42.1}, exceeding DriveZero's reported score by 2.7 points, with the second-best RC of 52.8. On the 436-scenario set, it achieves an HD-Score of \textbf{40.7} and the highest RC of \textbf{51.4}, outperforming DreamerAD by 8.8 HD-Score points.

\paragraph{State-of-the-art closed-loop driving on AlpaSim nuPlan.}
\methodname{} achieves the highest scene score of \textbf{91.04} on AlpaSim nuPlan (Table~\ref{tab:alpasim_nuplan}).
This performance exceeds TransFuser (py123d) and DrivoR by 0.74 and 2.30 points, respectively.
The gain comes from route progress (86.38\%); TransFuser has fewer infractions.

\paragraph{Leading performance on safety-critical NavSafe scenarios.}
On NavSafe-$\infty$, \methodname{} achieves the highest driving score of \textbf{68.98} and a joint-best event success rate of \textbf{50.71\%} among the evaluated learned policies (Table~\ref{tab:navsafe}).
It also maintains competitive performance across event categories, driving efficiency, and comfort, highlighting its ability to handle diverse safety-critical situations.

\paragraph{Competitive open-loop planning on NAVSIM v1.}
\methodname{} achieves a PDMS of \textbf{90.9} on NAVSIM v1, demonstrating competitive performance among recent end-to-end planners (Table~\ref{tab:navsim_main}).
This complements the closed-loop results, showing that the framework also delivers strong open-loop trajectory quality while using learned dynamics and rewards for policy optimization and test-time search.

\begin{table}[t]
  \centering
  \caption[NAVSIM v1 main results]{\textbf{Open-loop results on NAVSIM v1~\cite{dauner2024navsim} (\textit{navtest}).}
    All metrics are scaled by 100.
    Baselines retain their published configurations; best-of-N results are excluded.
    Bold marks the best result per column.}
  \label{tab:navsim_main}
  \begingroup
  \footnotesize
  \setlength{\tabcolsep}{1.5pt}
  \renewcommand{\arraystretch}{1.0}
  \begin{tabular*}{\linewidth}{@{\extracolsep{\fill}}l*{6}{c}@{}}
    \toprule
    Method & NC$\uparrow$ & DAC$\uparrow$ & TTC$\uparrow$ & Comf.$\uparrow$ & EP$\uparrow$ & PDMS$\uparrow$ \\
    \midrule
    TransFuser~\cite{chitta2023transfuser} & 97.7 & 92.8 & 92.8 & \textbf{100.0} & 79.2 & 84.0 \\
    LAW~\cite{li2025law} & 96.4 & 95.4 & 88.7 & 99.9 & 81.7 & 84.6 \\
    Epona~\cite{zhang2025epona} & 97.9 & 95.1 & 93.8 & 99.9 & 80.4 & 86.2 \\
    DiffusionDrive~\cite{liao2025diffusiondrive} & 98.2 & 96.2 & 94.7 & \textbf{100.0} & 82.2 & 88.1 \\
    WoTE~\cite{li2025wote} & 98.5 & 96.8 & 94.9 & 99.9 & 81.9 & 88.3 \\
    DriveLaW~\cite{xia2026drivelaw} & \textbf{99.0} & 97.1 & 96.7 & \textbf{100.0} & 81.3 & 89.1 \\
    AutoVLA ~\cite{zhou2025autovla} & 98.4 & 95.6 & \textbf{98.0} & 99.9 & 81.9 & 89.1 \\
    HAD~\cite{yao2026had} & 98.2 & 97.3 & 97.5 & \textbf{100.0} & \textbf{87.4} & 90.2 \\
    DriveVLA-W0 ~\cite{li2026drivevlaw0} & 98.7 & \textbf{99.1} & 95.3 & 99.3 & 83.3 & 90.2 \\
    DriveFuture~\cite{hong2026drivefuture} & 98.8 & \textbf{99.1} & 95.4 & \textbf{100.0} & 84.2 & 90.7 \\
    ReCogDrive~\cite{li2026recogdrive} & 97.9 & 97.3 & 94.9 & \textbf{100.0} & 87.3 & 90.8 \\
    \midrule
    \highlightours\textbf{\methodname{} (Ours)} & 98.7 & 98.8 & 95.4 & \textbf{100.0} & 85.1 & \textbf{90.9} \\
    \bottomrule
  \end{tabular*}
  \endgroup
\end{table}

\subsection{Ablation Studies}
\label{sec:experiments_ablations}

\begin{table}[!t]
  \centering
  \caption[Framework ablation]{\textbf{Core-component ablation on NAVSIM v1.} All variants use the \textit{navtest} split. WM denotes segmented planning with world-model feedback; TTO denotes test-time optimization; RL denotes model-based reinforcement learning. All variants are evaluated with 4\,s trajectories.}
  \label{tab:framework_ablation}
  \begingroup
  \footnotesize
  \setlength{\tabcolsep}{6pt}
  \renewcommand{\arraystretch}{1.15}
  \begin{tabular}{lccc|c}
    \toprule
    Variant & WM & TTO & RL & PDMS$\uparrow$ \\
    \midrule
    A: IL, direct 4\,s & $\times$ & $\times$ & $\times$ & 83.6  \\
    B: Segmented IL & $\checkmark$ & $\times$ & $\times$ & 87.5  \\
    C: IL + TTO & $\checkmark$ & $\checkmark$ & $\times$ & 89.3  \\
    D: RL & $\checkmark$ & $\times$ & $\checkmark$ & 89.1  \\
    E: RL + TTO & $\checkmark$ & $\checkmark$ & $\checkmark$ & \textbf{90.9} \\
    \bottomrule
  \end{tabular}
  \endgroup
\end{table}

\paragraph{Latent rollouts, model-based RL, and TTO improve planning.}
Table~\ref{tab:framework_ablation} examines the contributions of latent rollouts, RL, and TTO on \textit{navtest}.
With the same planning head and otherwise matched training settings, replacing direct 4\,s prediction (A) with two 2\,s segments linked by world-model feedback (B) raises PDMS from 83.6 to 87.5.
Starting from the same supervised checkpoint B, TTO (C) and model-based RL without search (D) independently improve PDMS to 89.3 and 89.1, respectively.
Applying TTO to the RL-updated policy (E) further increases PDMS to \textbf{90.9}, gaining 1.8 points over RL alone and 7.3 over direct prediction.
This further gain highlights the complementary benefits of RL and TTO.

\begin{figure*}[!t]
  \centering
  \includegraphics[width=\textwidth,keepaspectratio]{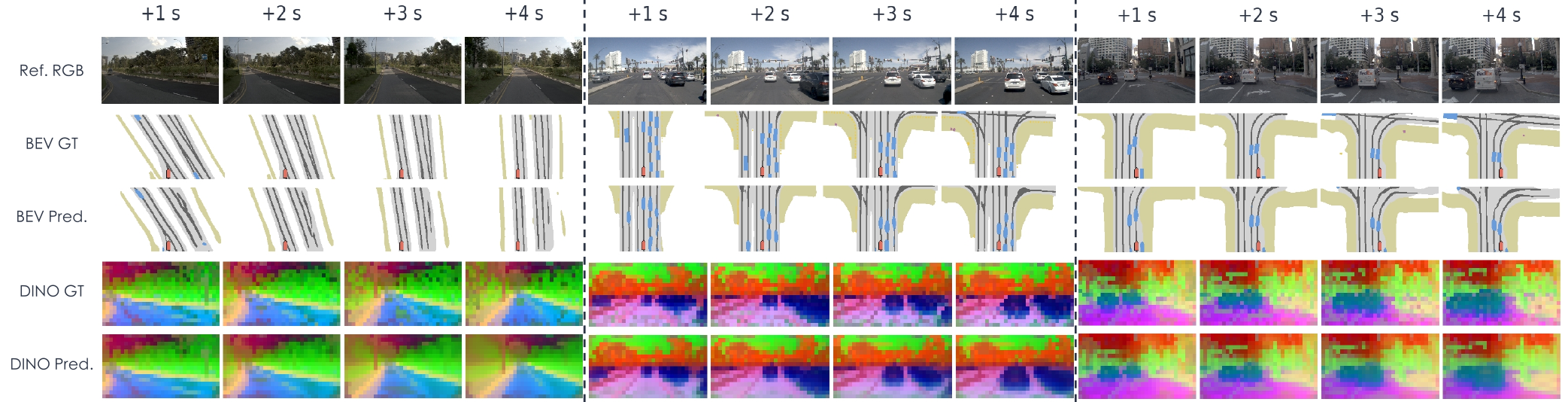}
  \caption[Qualitative visualization of world-model rollouts]{%
  \textbf{Qualitative visualization of world-model rollouts.}
  Predicted and ground-truth BEV maps and DINO features are compared at
  1, 2, 3, and 4\,s in three \textit{navtest} scenes, with recorded RGB
  frames shown for reference.
  DINO predictions and ground truth share a PCA projection within each scene.}
  \label{fig:world_model_rollout}
\end{figure*}

\begin{table}[!t]
  \centering
  \caption[Generated-data ablation]{\textbf{Effect of generated data on world modeling.} We report DINO cosine distance for prediction and normalized branch difference error for action controllability (Eq.~\ref{eq:wm_action_control}). Lower is better for all metrics.}
  \label{tab:wm_data_ablation}
  \begingroup
  \footnotesize
  \setlength{\tabcolsep}{3pt}
  \begin{tabular}{@{\extracolsep{\fill}}lccccc@{}}
    \toprule
    \multirow{2}{*}{WM training data}
      & \multicolumn{3}{c}{All patches $\downarrow$}
      & Near-dyn.$\downarrow$ & Act. ctrl.$\downarrow$ \\
    \cmidrule(lr){2-4}\cmidrule(lr){5-5}\cmidrule(l){6-6}
      & 1\,s & 2\,s & 4\,s & 4\,s & 4\,s \\
    \midrule
    Copy-last reference & 0.377 & 0.418 & 0.464 & 0.547 & \textemdash \\
    \midrule
    Navtrain & 0.185 & 0.211 & 0.246 & 0.312 & 0.953 \\
    Navtrain + 1/5 WE & 0.173 & 0.197 & 0.231 & 0.295 & 0.861 \\
    Navtrain + Full WE & \textbf{0.160} & \textbf{0.182} & \textbf{0.214} & \textbf{0.281} & \textbf{0.807} \\
    \bottomrule
  \end{tabular}
  \endgroup
\end{table}

\paragraph{Generated data improve world-model prediction and action controllability.}
We evaluate future prediction and action controllability with three training sets: Navtrain, Navtrain + 1/5 WE, and Navtrain + Full WE (Table~\ref{tab:wm_data_ablation}).
Here, WE denotes generated branches from \datasetname{}.

On 1,000 sampled \textit{navtest} scenes, we compare action-conditioned rollouts with DINO features of recorded future frames.
Cosine distance is averaged over frames and scenes for all patches and for vehicle/pedestrian regions within 20\,m (Near-dyn.); copy-last repeats the last observed features.
Full WE lowers prediction error at every horizon, reducing the 4\,s all-patch and Near-dyn. errors from 0.246 to 0.214 and from 0.312 to 0.281, respectively.

For action controllability, we generate five branches for each of 200 \textit{navtest} source scenes (Sec.~\ref{sec:method_data}) and roll out their ego actions from a shared history.
We measure normalized branch difference error (BDE):
\begin{equation}
  \resizebox{0.90\columnwidth}{!}{$\displaystyle
    e_s = \frac{\sum_{i<j}\lVert\Delta\hat{Z}_{s,ij}-\Delta Z_{s,ij}\rVert_F^2}
                {\sum_{i<j}\lVert\Delta Z_{s,ij}\rVert_F^2},
    \quad \mathrm{BDE} = \frac{1}{|\mathcal{S}|}\sum_{s\in\mathcal{S}} e_s.
  $}
  \label{eq:wm_action_control}
\end{equation}
Here, $\Delta\hat{Z}_{s,ij}$ and $\Delta Z_{s,ij}$ collect predicted and ground-truth differences between L2-normalized DINO features of branches $i$ and $j$ in scene $s$, across camera patches and future steps up to 4\,s; $\mathcal{S}$ denotes the evaluation scenes.
Lower BDE indicates more accurate action-conditioned scene changes; predicting the same future for all actions yields a reference value of one.
Full WE reduces BDE from 0.953 to 0.807 (15.2\%), compared with 0.861 for 1/5 WE.

\begin{figure}[!tbp]
  \centering
  \includegraphics[width=0.9\columnwidth]{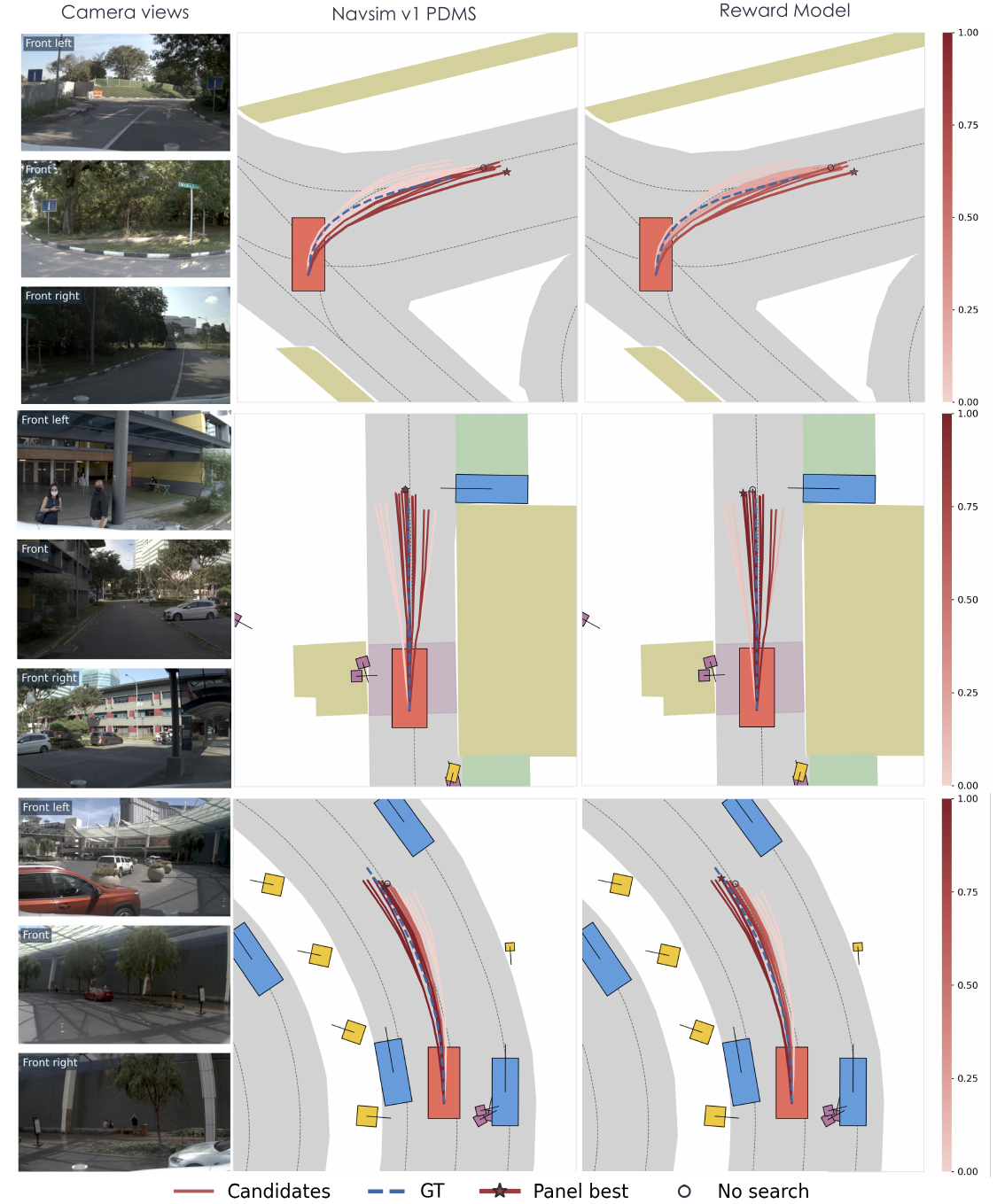}
  \caption[Candidate trajectories and reward-based selection]{%
  \textbf{Candidate trajectories and reward-based selection.}
  Each row shows a \textit{navtest} scene (left).
  The middle and right panels display its 15 candidate trajectories,
  colored by reference PDMS and learned reward, respectively.
  Darker red indicates higher scores on a shared $[0,1]$ scale.
  Blue dashed lines denote recorded trajectories; thick starred curves
  mark each panel's highest-scoring candidate, and circles mark the
  policy output without TTO.}
  \label{fig:planning_reward}
\end{figure}

\begin{table}[!t]
  \centering
  \caption[Zero-shot reward-guided search on HUGSIM]{\textbf{Frozen reward guidance improves zero-shot driving on HUGSIM.} All models are frozen. We compare reward-model predictions for original and TTO-selected candidates, and HUGSIM performance without and with TTO. Score is the composite candidate reward. We report per-dataset gains and overall scores, scaled by 100 and averaged equally over 436 scenes.}
  \label{tab:hugsim_reward_generalization}
  \begingroup
  \footnotesize
  \setlength{\tabcolsep}{1.5pt}
  \renewcommand{\arraystretch}{1.15}
  \begin{tabular*}{\linewidth}{@{\extracolsep{\fill}}lcccc@{}}
    
    \toprule
    \multirow{3}{*}{Dataset}
      & \multicolumn{2}{c}{Reward Model (pred.)}
      & \multicolumn{2}{c}{HUGSIM (eval.)} \\
      & \multicolumn{2}{c}{Original $\to$ TTO-selected}
      & \multicolumn{2}{c}{Without TTO $\to$ With TTO} \\
    \cmidrule(lr){2-3}\cmidrule(l){4-5}
      & $\Delta$Score $\uparrow$ & $\Delta$NC $\uparrow$
      & $\Delta$HD-Score $\uparrow$ & $\Delta$NC $\uparrow$ \\
    \midrule

    nuScenes~\cite{caesar2020nuscenes} & +5.0 & +3.3 & +11.3 & +12.1 \\
    KITTI-360~\cite{liao2022kitti} & +3.8 & +3.7 & +16.0 & +20.5 \\
    Waymo~\cite{sun2020scalability} & +4.7 & +3.1 & +13.2 & +12.4 \\
    PandaSet~\cite{xiao2021pandaset} & +2.8 & +1.9 & +9.1 & +10.3 \\
\midrule
\multirow{2}{*}{\textbf{Overall}}
  & Score $\uparrow$ & NC $\uparrow$ & HD-Score $\uparrow$ & NC $\uparrow$ \\
  & $71.6\!\to\!\mathbf{75.6}$ & $83.6\!\to\!\mathbf{86.5}$
  & $28.3\!\to\!\mathbf{40.7}$ & $51.1\!\to\!\mathbf{64.9}$ \\
\bottomrule
  \end{tabular*}
  \endgroup
\end{table}

\paragraph{Learned rewards generalize across driving datasets.}
\label{sec:experiments_rollout_reward}
To assess whether the reward model provides reliable guidance beyond the training domain, we compare the policy's results with and without TTO under matched evaluation settings on all 436 HUGSIM scenarios (Table~\ref{tab:hugsim_reward_generalization}).
TTO improves trajectory selection, increasing the predicted composite reward from 71.6 for the original policy candidates to 75.6 for the selected trajectories, and predicted NC from 83.6 to 86.5.
These predicted gains correspond to improved closed-loop performance: the evaluated HD-Score rises from 28.3 to 40.7 (+12.4 points), while NC increases from 51.1 to 64.9 (+13.8 points).
Across all four zero-shot datasets, predicted and evaluated metrics improve together, demonstrating that our learned reward guidance generalizes beyond the training domain.

\begin{table}[!t]
  \centering
  \caption[World-model rollout efficiency]{\textbf{World-model rollout efficiency.} Online cost for eight future steps with one rollout per call. Latency excludes scene/context preparation; throughput is its reciprocal. Output denotes the representation at each future step.}
  \label{tab:rollout_efficiency}
  \begingroup
  \footnotesize
  \setlength{\tabcolsep}{2pt}
  \renewcommand{\arraystretch}{1.2}
  \begin{tabular*}{\linewidth}{@{\extracolsep{\fill}}lllcc@{}}
    \toprule
    Method & Model Type & Output
      & \shortstack{Latency$\downarrow$\\(ms)}
      & \shortstack{Throughput$\uparrow$\\(traj./s)} \\
    \midrule
    World Engine~\cite{worldengine2026} & 3DGS & 3-view
      & 4651.5 & 0.215 \\
    Epona~\cite{zhang2025epona} & Video & 1-view
      & 16051.3 & 0.062 \\
    Cosmos3-Nano~\cite{agarwal2026cosmos} & Video & 1-view
      & 2940.6 & 0.340 \\
    \textbf{\methodname{}} & Latent & 3-view
      & 332.6 & 3.0 \\
    \bottomrule
  \end{tabular*}
  \endgroup
\end{table}

\paragraph{Latent Rollouts Enable Efficient Inference.}
\label{sec:experiments_efficiency}
Table~\ref{tab:rollout_efficiency} compares the online inference cost of latent rollouts, 3D Gaussian rendering, and video generation.
All methods are evaluated on a single RTX 4090 (48 GB variant).
Each method generates 8 future steps from a fixed input scene, with one rollout per call.
We report mean latency over 20 runs after 5 warm-up runs, excluding model loading, scene/context preparation, and output-file writing.
Under this protocol, \methodname{} generates eight future steps in 332.6\,ms, achieving a serial throughput of 3.0 rollouts/s.
Under the reported configurations, this corresponds to $8.8\times$--$48.3\times$ speedups over the rendering-based and video-based alternatives, making repeated world-model queries more practical for planning and policy optimization.

\subsection{Qualitative Results}
\label{sec:experiments_qualitative}
\noindent\textbf{Multi-step world-model predictions.}
Figure~\ref{fig:world_model_rollout} shows autoregressive predictions conditioned on recorded ego actions, without access to future observations.
Predicted DINO features capture changes in road appearance and prominent vehicles, while decoded BEV maps retain the main road geometry and approximate traffic locations throughout the 4\,s rollout.

\noindent\textbf{Reward-guided candidate selection.}
In Figure~\ref{fig:planning_reward}, learned rewards broadly agree with reference PDMS in distinguishing low-scoring deviations from high-scoring paths.
In all three scenes, the reward-selected trajectory lies among the candidates with high reference scores.

\section{Conclusion}
\label{sec:conclusion}

We present \methodname{}, an end-to-end driving framework built on closed-loop latent imagination.
Trained on \datasetname{}, its dynamics and reward models support efficient model-based RL and TTO without further simulator interaction.
The framework achieves state-of-the-art closed-loop results on HUGSIM and AlpaSim nuPlan, leading safety-critical results on NavSafe-$\infty$, and competitive open-loop performance on NAVSIM~v1.

\section*{LLM Usage Statement}
We used OpenAI ChatGPT and Codex to assist with parts of the code implementation and experimental workflow, including debugging, evaluation scripts, and result aggregation. 
These tools also helped refine the language, format the manuscript in LaTeX, generate some image assets, and check for typographical errors.
All experimental results and manuscript content were reviewed and verified by the authors, who take full responsibility for the accuracy and integrity of the work.

{
    \small
    \bibliographystyle{ieeenat_fullname}
    \bibliography{main}
}

\clearpage
\setcounter{page}{1}
\maketitlesupplementary
\appendix



\addtocontents{toc}{\protect\setcounter{tocdepth}{2}}
{\makeatletter
\setcounter{tocdepth}{-1}
\def\tocskipdot\hskip -1em.#1{\ifx#1\nobreakspace\expandafter\@gobble\fi}%
\def\numberline#1{\hb@xt@\@tempdima{#1.\hfil}\@ifnextchar\hskip\tocskipdot{}}%
\tableofcontents
\setcounter{tocdepth}{2}}

\section{Dataset Statistics and Trajectory Coverage}
\label{app:dataset_statistics}

\begin{table*}[!t]
  \centering
  \caption[LaGym-Data statistics]{\textbf{\datasetname{} statistics.}
  Dataset structure, safety violations, and within-scene branch diversity.
  Branch separation is averaged over all pairs within a scene and then equally across eligible scenes.}
  \label{tab:lagym_data_statistics}
  \begingroup
  \footnotesize
  \setlength{\tabcolsep}{3pt}
  \renewcommand{\arraystretch}{1.12}
  \begin{minipage}[t]{0.48\textwidth}
    \vspace{0pt}
    \centering
    \begin{tabular*}{\linewidth}{@{\extracolsep{\fill}}lr@{}}
      \toprule
      \multicolumn{2}{@{}l}{\textbf{(a) Dataset structure}} \\
      \midrule
      Source scenes in export & 101,111 \\
      Source scenes with valid trajectories & 101,060 \\
      Valid generated trajectories & 502,541 \\
      Branches per scene (configured) & 5 \\
      Source scenes with all five valid branches & 99,055 \\
      Trajectories with complete 4\,s futures & 367,751 \\
      Trajectories with shorter observed prefixes & 134,790 \\
      \bottomrule
    \end{tabular*}
  \end{minipage}\hfill
  \begin{minipage}[t]{0.49\textwidth}
    \vspace{0pt}
    \centering
    \begin{tabular*}{\linewidth}{@{\extracolsep{\fill}}lrr@{}}
      \toprule
      \multicolumn{3}{@{}l}{\textbf{(b) Safety statistics}} \\
      \midrule
      Component & Violating / labelled & Rate \\
      NC & 62,422 / 502,541 & 12.42\% \\
      DAC & 108,764 / 502,541 & 21.64\% \\
      TTC & 52,159 / 501,279 & 10.41\% \\
      \midrule
      \multicolumn{2}{@{}l}{NC/DAC breakdown} & Count \\
      \multicolumn{2}{@{}l}{Neither NC nor DAC violation} & 334,570 \\
      \multicolumn{2}{@{}l}{NC violation only} & 59,207 \\
      \multicolumn{2}{@{}l}{DAC violation only} & 105,549 \\
      \multicolumn{2}{@{}l}{Both NC and DAC violations} & 3,215 \\
      \bottomrule
    \end{tabular*}
  \end{minipage}

  \vspace{6pt}
  \begin{tabular*}{\textwidth}{@{\extracolsep{\fill}}lrrr@{}}
    \toprule
    \multicolumn{4}{@{}l}{\textbf{(c) Within-scene branch diversity}} \\
    \midrule
    Horizon (s) & Eligible source scenes & Mean trajectory separation (m) & Mean endpoint separation (m) \\
    1 & 98,644 & 0.370 & 0.642 \\
    2 & 79,003 & 0.770 & 1.290 \\
    4 & 37,688 & 1.264 & 2.028 \\
    \bottomrule
  \end{tabular*}
  \endgroup
\end{table*}

\paragraph{Dataset structure.}
\Cref{tab:lagym_data_statistics} summarizes \datasetname{}.
From 502,841 exported sequences across 101,111 source scenes, we retain 502,541 valid trajectories from 101,060 scenes.
The analysis starts at the last history frame and uses up to 4\,s of observed future motion, including shorter prefixes without padding or extrapolation.

\paragraph{Safety statistics.}
As reported in Sec.~\ref{sec:method_data}, the NC and DAC violation rates are 12.42\% and 21.64\%, respectively.
A total of 3,215 trajectories violate both NC and DAC.
Among the 501,279 trajectories with valid TTC labels, 52,159 (10.41\%) violate the TTC criterion.

\begin{figure}[!ht]
  \centering
  \includegraphics[width=\linewidth]{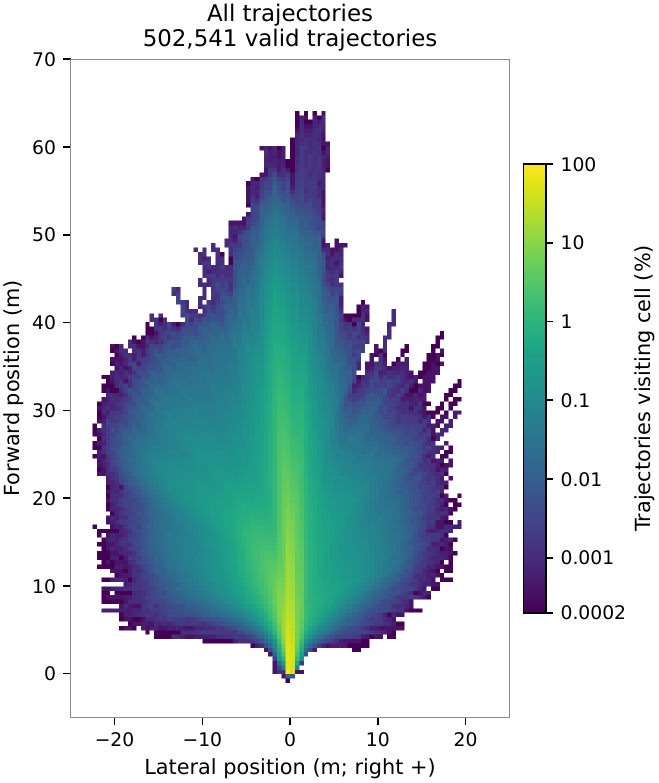}
  \caption[Overall trajectory coverage]{\textbf{Overall spatial coverage of \datasetname{}.}
  All 502,541 valid trajectories are aligned to their initial ego pose, with forward pointing up and right pointing right.
  Colors show the percentage of trajectories visiting each $0.5\,\mathrm{m}\times0.5\,\mathrm{m}$ cell on a logarithmic scale; unvisited cells are white.
  Each trajectory contributes its observed prefix up to 4\,s.}
  \label{fig:lagym_data_heatmap_overall}
\end{figure}

\paragraph{Trajectory coverage.}
\Cref{fig:lagym_data_heatmap_overall} aggregates all five branches in the initial ego frame.
Each ego-center path contributes at most once per cell, including the shared origin, and counts are divided by all 502,541 trajectories.

\paragraph{Within-scene branch diversity.}
We retain scenes whose five branches share the same history and cover the requested horizon.
Distances are averaged over all ten branch pairs at 0.5\,s intervals, then equally across scenes; endpoint separation uses only the final sample.
At 4\,s, mean trajectory and endpoint separations are 1.264\,m and 2.028\,m.
Eligible scene subsets differ across horizons.

\begin{figure*}[p]
  \centering
  \includegraphics[width=\textwidth,height=0.90\textheight,keepaspectratio]{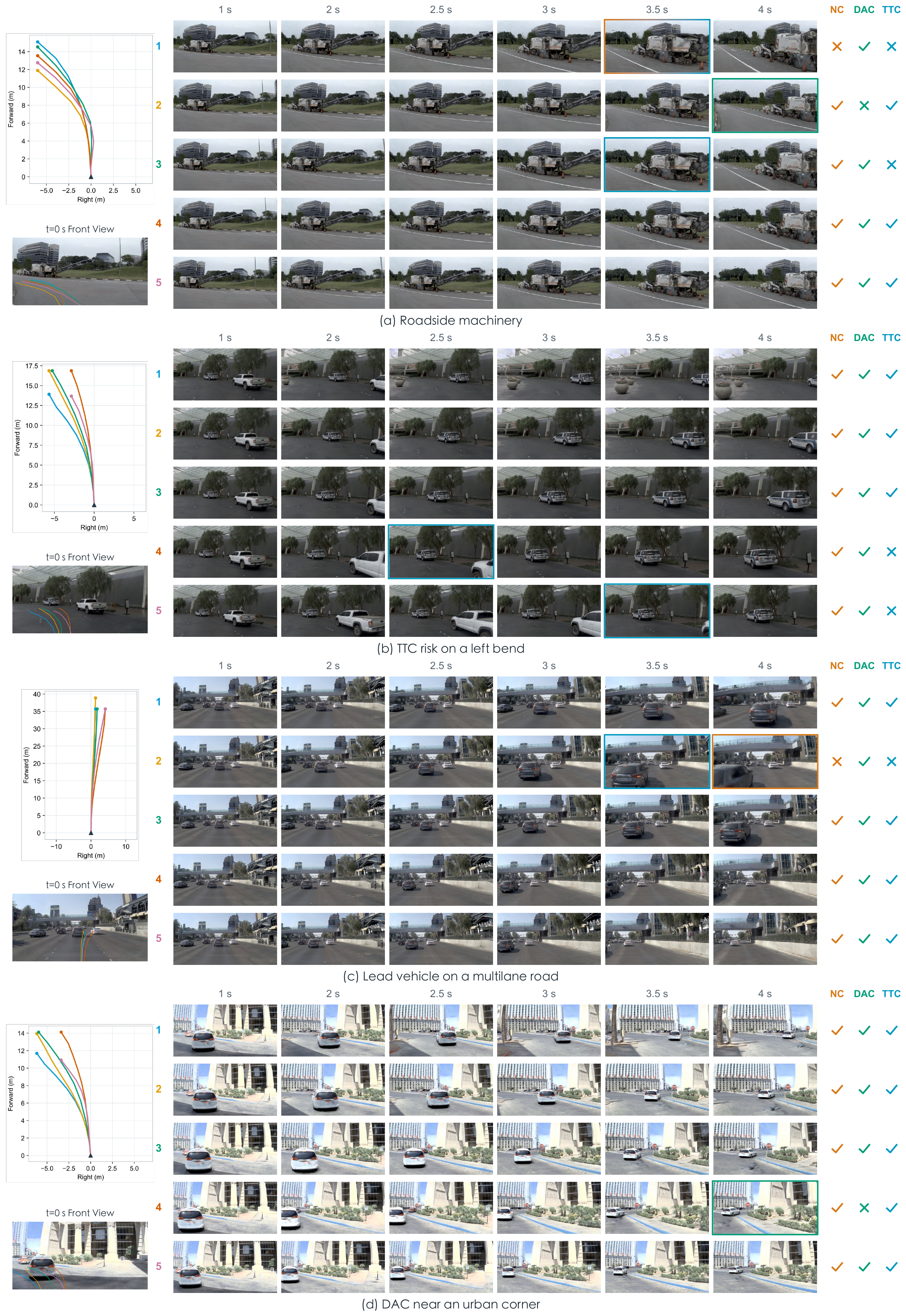}
  \caption[Additional dataset examples (a--d)]{%
    \textbf{Additional examples from \datasetname{} (a--d).}
    Each scene shows five trajectory branches, their BEV paths and initial front-camera view,
    followed by front-camera frames at 1, 2, 2.5, 3, 3.5, and 4\,s.
    Check and cross marks indicate compliance and violation for NC, DAC, and TTC.}
  \label{fig:additional_dataset_examples_1}
\end{figure*}

\begin{figure*}[p]
  \centering
  \includegraphics[width=\textwidth,height=0.90\textheight,keepaspectratio]{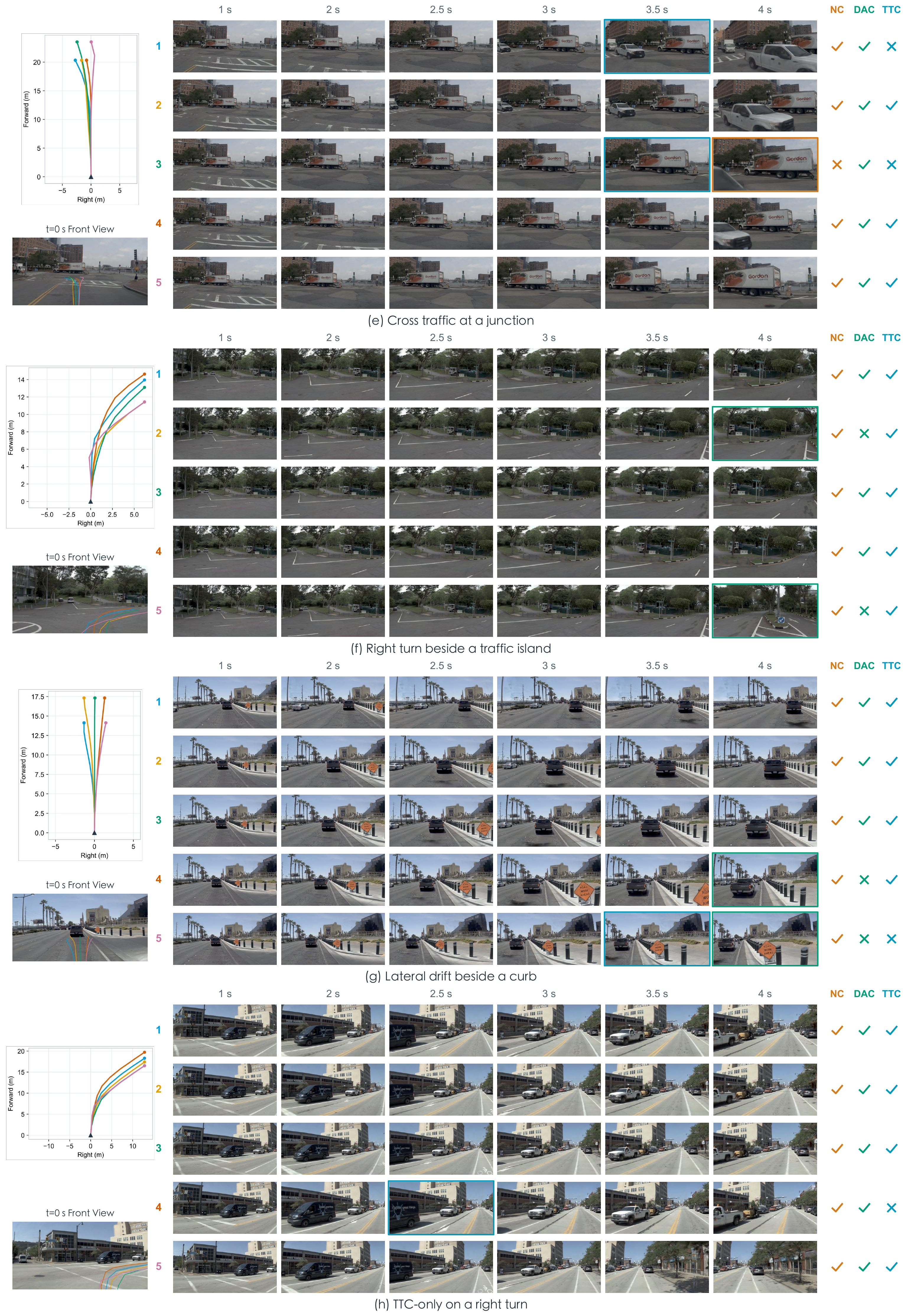}
  \caption[Additional dataset examples (e--h)]{%
    \textbf{Additional examples from \datasetname{} (e--h).}
    Four further scenes are shown using the same layout and NC/DAC/TTC annotations as
    \cref{fig:additional_dataset_examples_1}.}
  \label{fig:additional_dataset_examples_2}
\end{figure*}

\paragraph{Additional dataset examples.}
\Cref{fig:additional_dataset_examples_1,fig:additional_dataset_examples_2} present eight additional scenes with five branches per scene, showing front-camera sequences, BEV trajectories, and NC/DAC/TTC annotations.

\section{Architecture, Training, and Search Settings}
\label{app:model_training}

\paragraph{Visual representation and latent dynamics.}
A frozen DINOv2 encoder~\cite{oquab2023dinov2} extracts patch features from multi-camera observations.
The world model encodes their history with spatiotemporal and cross-view attention.
Ego actions are represented by local motion increments $a_t=(\Delta x_t,\Delta y_t,\Delta\psi_t)$; their embeddings condition future queries and modulate the prediction decoder.
Future features are supervised with
\begin{equation}
  \ell_{\mathrm{feat}}(\hat z,z)
  =\operatorname{SmoothL1}(\hat z,z)
  +\lambda_{\mathrm{cos}}\bigl[1-\cos(\hat z,z)\bigr],
  \label{eq:world_model_loss}
\end{equation}
averaged over camera patches and prediction steps.
Training combines observed-history prediction with multi-step rollouts that mix observed and predicted context frames, exposing the model to its own predictions.

\paragraph{Reward architecture and joint supervision.}
A geometry decoder uses camera calibration to transform observed or predicted visual features into BEV features $b_t$.
For each transition, the reward model encodes the current and next BEV features, their difference, and the action as $(b_t,b_{t+1},b_{t+1}-b_t,a_t)$.
A causal GRU processes these transition embeddings to predict NC, DAC, and TTC scores.
We train the reward model on both observed transitions and transitions whose next-step visual features are predicted by the world model using the corresponding dataset actions.
Both types of transitions use the same offline PDM labels, with higher loss weights for safety violations.
The world and reward models are jointly trained on the same sequences using visual feature prediction and safety-score losses, together with BEV semantic supervision for the geometry decoder.

\paragraph{Policy supervision and coordinate handling.}
With the world and reward models frozen, the diffusion policy conditions on a readout of latent history and the ego state, including motion and navigation-command information.
Imitation learning regresses clean expert segments from noisy trajectories using position and wrapped-heading errors.
For later stages, the preceding predicted segment determines the imagined context, and the remaining expert trajectory is transformed into that segment's endpoint frame for supervision.
Velocity and acceleration are expressed in the new ego frame; predicted segments are transformed back to the initial frame before concatenation.
This matches the imagined-state interface used in subsequent policy optimization and search.


\begin{table*}[!t]
  \centering
  \caption[Tree-GRPO and branching-factor ablations]{\textbf{Tree-GRPO and branching-factor ablations on NAVSIM v1 (\textit{navtest}).}
  The baseline is the two-stage supervised policy before RL. $K_1$ and $K_2$ denote the numbers of first-stage candidates and continuations per candidate during RL training; the sample count is the total number of complete trajectories per scene, $K_1K_2$.
  All policies are evaluated without TTO and output 4\,s trajectories. All evaluation metrics are scaled by 100 and reported to three decimal places.}
  \label{tab:tree_grpo_ablation}
  \begingroup
  \small
  \setlength{\tabcolsep}{4pt}
  \renewcommand{\arraystretch}{1.2}
  \begin{tabular*}{\textwidth}{@{\extracolsep{\fill}}lcc*{6}{c}@{}}
    \toprule
    \multirow{2}{*}{Policy / RL objective}
      & \multicolumn{2}{c}{RL sampling}
      & \multicolumn{6}{c}{Evaluation without TTO} \\
    \cmidrule(lr){2-3}\cmidrule(l){4-9}
      & $K_1\times K_2$ & Samples / scene
      & NC$\uparrow$ & DAC$\uparrow$ & TTC$\uparrow$ & Comf.$\uparrow$ & EP$\uparrow$ & PDMS$\uparrow$ \\
    \midrule
    IL policy (baseline) & \textemdash & \textemdash &98.234 &95.966 &93.949 &99.926 &82.003 &87.456 \\
    \midrule
    Flat GRPO & $8\times4$ & 32 &98.370 &97.382 &94.805 &99.992 &83.160 &89.021 \\
    Tree-GRPO & $8\times4$ & 32 &98.378 &97.456 &94.261 &100.000 &83.691 &89.061 \\
    \midrule
    Flat GRPO & $4\times2$ & 8 &98.255 &97.053 &94.204 &99.967 &83.325 &88.637 \\
    Tree-GRPO & $4\times2$ & 8 &98.448 &97.357 &94.187 &100.000 &83.687 &88.987 \\
    \midrule
    Flat GRPO & $2\times4$ & 8 &98.209 &97.085 &94.229 &99.984 &82.933 &88.479 \\
    Tree-GRPO & $2\times4$ & 8 &98.337 &97.423 &94.089 &99.975 &83.870 &89.050 \\
    \bottomrule
  \end{tabular*}
  \endgroup
\end{table*}

\paragraph{RL training settings.}
We initialize RL from the supervised policy and keep the world and reward models frozen.
For each batch, we collect imagined trajectories with the current policy and reuse them for four PPO-style policy updates, holding the sampled trajectories, advantages, and old-policy log probabilities fixed.
The updated policy is used to collect the next rollout batch.
Optimization uses the clipped objective in \cref{eq:clipped_policy_loss} with a KL penalty to a frozen copy of the supervised policy.
We train for 12{,}000 optimizer steps and evaluate the final checkpoint.

\paragraph{Test-time search settings.}
On NAVSIM v1, TTO uses two 2\,s stages: we expand each of five first-stage candidates with three continuations, yielding $5\times3=15$ complete 4\,s trajectories.
For closed-loop control on AlpaSim nuPlan and NavSafe-$\infty$, we use four first-stage candidates with two continuations each, yielding $4\times2=8$ complete 4\,s trajectories.
On HUGSIM, we score six candidates for the first 2\,s segment and expand only the highest-scoring one with three continuations for the second 2\,s segment.

\section{Tree-GRPO and Branching-Factor Ablations}
\label{app:tree_grpo_ablation}

\paragraph{Credit assignment.}
\Cref{tab:tree_grpo_ablation} compares Tree-GRPO with a flat GRPO variant and the two-stage supervised policy before reinforcement learning.
All policies are evaluated on NAVSIM v1 \textit{navtest} with 4\,s trajectories and without test-time optimization, so the comparison measures the learned policy directly.
The flat variant retains the same two-stage sampling tree but normalizes the rewards of all $K_1K_2$ complete trajectories within each scene as a single group.
Each leaf's advantage supervises both its first-stage segment and its continuation.
A shared first-stage segment therefore contributes $K_2$ leaf-specific clipped loss terms, which are averaged within the objective rather than producing $K_2$ separate optimizer steps.
Tree-GRPO instead uses the parent- and sibling-relative advantages in \cref{eq:tree_advantages}.

\paragraph{Branching structure and training budget.}
We compare both credit-assignment rules with $(K_1,K_2)\in\{(8,4),(4,2),(2,4)\}$; all other training settings are shared with the main experiments (\cref{app:model_training}).

\paragraph{Effect of branching and credit assignment.}
Model-based RL is relatively insensitive to the tested branching configurations: both flat GRPO and Tree-GRPO consistently outperform the IL baseline in PDMS, with scores ranging from 88.479 to 89.021 and from 88.987 to 89.061, respectively.
These gains persist when the number of sampled trajectories per scene is reduced from 32 to eight.
Within each configuration, Tree-GRPO achieves higher final PDMS than flat GRPO by 0.040, 0.350, and 0.571 points for $8\times4$, $4\times2$, and $2\times4$, respectively.
Its advantage holds across all three candidate allocations and is larger in the smaller-sample settings.
Overall, these results support the effectiveness of model-based RL across the tested branching structures and show that tree-structured credit assignment consistently improves aggregate planning performance.

\section{Rollout Efficiency Benchmark}
\label{app:rollout_efficiency}

\paragraph{Measurement scope.}
We fix one scene and generate eight future steps per call, with five
warm-up runs followed by 20 timed runs. Each call starts from the same
prepared scene or observation history. Latency measures one complete
eight-step output after preparation; serial throughput is its reciprocal,
$1000/\bar{t}$ trajectories per second when mean latency $\bar{t}$ is in
milliseconds. Model loading, scene/context preparation, and output-file
writing are excluded from online latency. The methods retain their own
temporal discretization and output representation; the comparison fixes
the number of future steps rather than their physical duration.

\paragraph{World Engine.}
The renderer produces three RGB camera views at each future step,
using eight samples at 0.5\,s intervals. Scene-asset loading, camera
calibration, and sensor-cache initialization are preparation stages.
Online timing includes scene updates, rendering, image conversion, and
transfer of RGB outputs to the CPU. The offline training time required
to construct the scene assets was not recorded and is excluded from
this comparison.

\paragraph{Epona.}
We use ten historical front-camera images at a resolution of
$512\times1024$ (height $\times$ width), with recorded ego motion as
the conditioning trajectory. Each of the eight predicted frames uses
100 sampling steps. The first six frames are decoded as a temporal
patch, followed by a two-frame tail using the image-decoding path.
Weights and image encoding/decoding use FP32, with BF16 autocasting
for visual generation. History encoding is measured separately;
online timing includes prediction, RGB decoding, transfer to the CPU,
and conversion to uint8. Trajectory prediction is not executed.

\paragraph{Cosmos3-Nano.}
Using the official nvidia/Cosmos3-Nano checkpoint, we jointly
predict eight future RGB frames from one image and fixed actions
(0.1\,s intervals, 30 sampling steps), with \texttt{torch.compile} and
diffusion cache enabled. Timing covers generation, RGB decoding to
uint8, and CPU transfer, excluding guardrail checks.

\paragraph{\methodname{}.}
The model returns three-view latent features at each of eight future
steps, sampled at 0.5\,s intervals. Historical image loading,
preprocessing, transfer to the GPU, and visual encoding are preparation
stages. Online timing covers action conditioning, autoregressive latent
prediction, and output rearrangement. The output remains in latent form
on the GPU; no RGB decoding is performed.

\section{More Visualizations}
\label{app:more_visualizations}

\begin{figure*}[p]
  \centering
  \includegraphics[width=\textwidth,height=0.88\textheight,keepaspectratio]{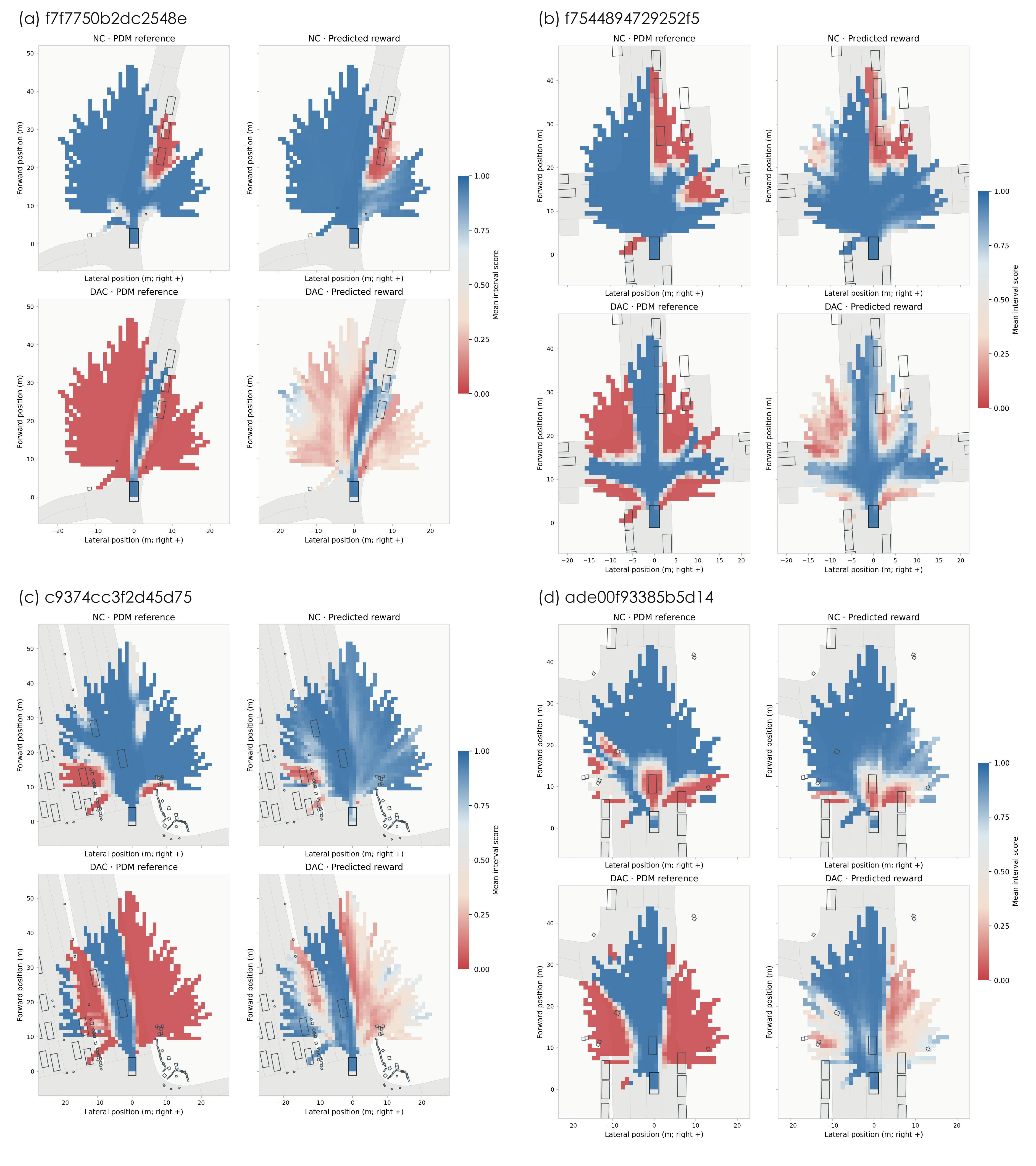}
  \caption[Reward heatmap visualizations]{%
    \textbf{Reward heatmap visualizations.}
    For each of four scenes, the left and right columns show PDM reference and predicted reward scores, respectively; the top and bottom rows show NC and DAC.
    Both scorers evaluate the same 512 PDM-executed trajectories per scene.
    Colors indicate mean scores of 0.5\,s trajectory segments traversing each $1\,\mathrm{m}\times1\,\mathrm{m}$ cell, from red (low) to blue (high), on a shared $[0,1]$ scale.
    Vehicles are shown at the initial time.}
  \label{fig:supp_reward_heatmaps}
\end{figure*}

\paragraph{Reward heatmap visualizations.}
We select 512 representative trajectories by clustering the trajectory vocabulary.
The PDM scorer and our reward model score each 0.5\,s segment of the same PDM-executed trajectories.
Scores are averaged over segments traversing each $1\,\mathrm{m}\times1\,\mathrm{m}$ BEV cell to form NC and DAC heatmaps.
\Cref{fig:supp_reward_heatmaps} presents four examples.
We focus on NC and DAC because they are the primary multiplicative safety terms in the planning score, providing a focused assessment of the reward model's safety prediction performance.
In these examples, the predicted heatmaps broadly match the shapes and boundaries of low- and high-score regions in the PDM reference, but tend to assign higher scores.
Possible contributors include an imbalance in the training labels and limited visual evidence from current and historical frames.
Vehicles or obstacles that are occluded or outside the camera views may be missed in imagined rollouts, leading to overly optimistic safety scores.
Despite this bias, the distinction between safer and riskier regions is preserved, providing useful reward signals for model-based RL and TTO.

\begin{figure*}[p]
  \centering
  \includegraphics[width=\textwidth,keepaspectratio]{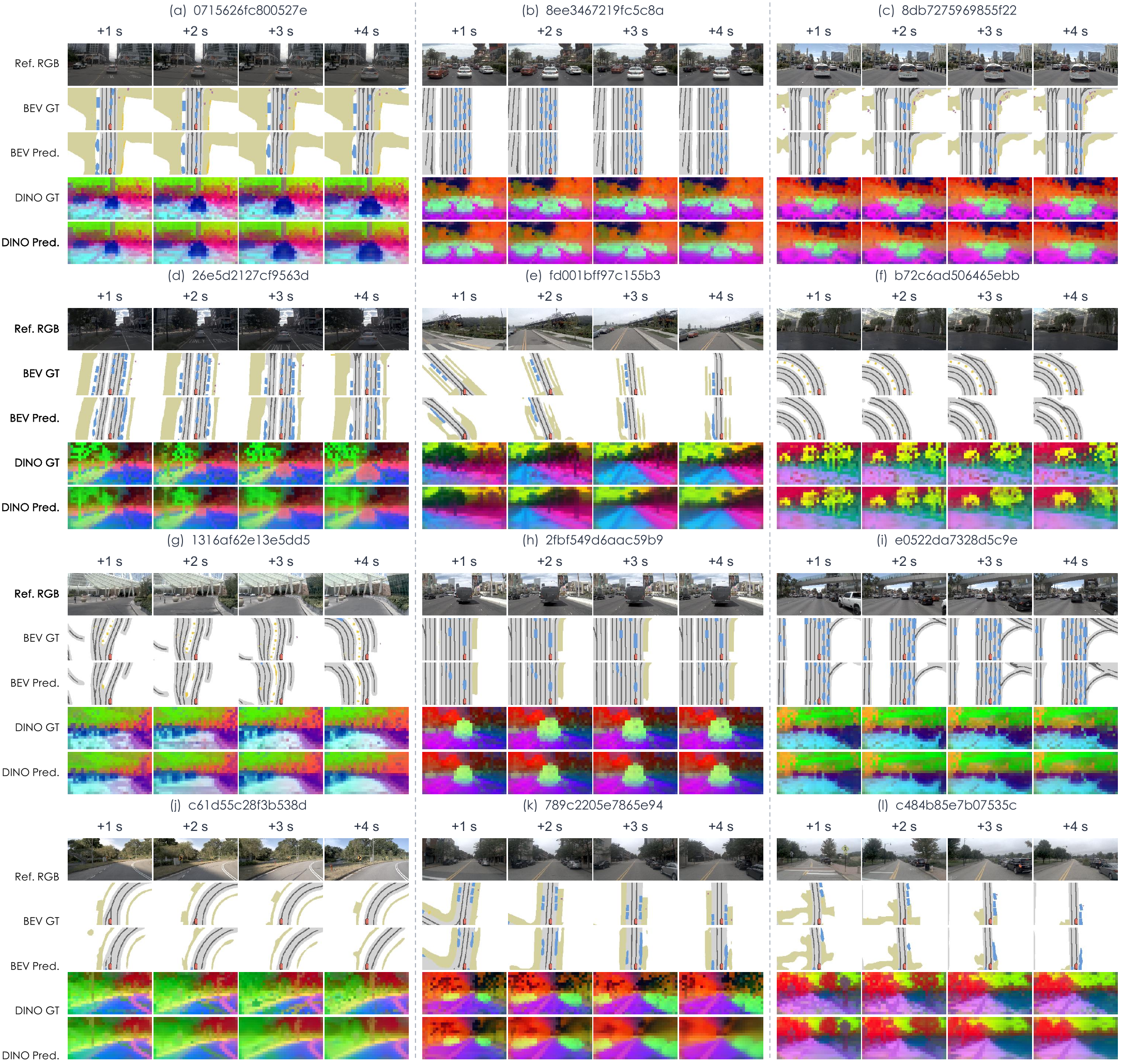}
  \caption[Additional world-model rollout visualizations]{%
    \textbf{Additional world-model rollout visualizations.}
    Each example contains reference RGB frames, ground-truth and predicted BEV maps,
    and ground-truth and predicted DINO features at four future timestamps.
    GT and Pred. denote ground truth and prediction, respectively.}
  \label{fig:additional_world_model_rollouts}

\end{figure*}

\paragraph{Additional rollout visualizations.}
\Cref{fig:additional_world_model_rollouts} extends the qualitative examples in
\cref{fig:world_model_rollout} with rollouts for twelve \textit{navtest} scenes.
We compare predicted BEV maps and DINO features with their ground-truth
counterparts at 1, 2, 3, and 4\,s, with recorded RGB frames shown for reference.

\begin{figure*}[p]
  \centering
  \includegraphics[width=\textwidth,height=0.90\textheight,keepaspectratio]{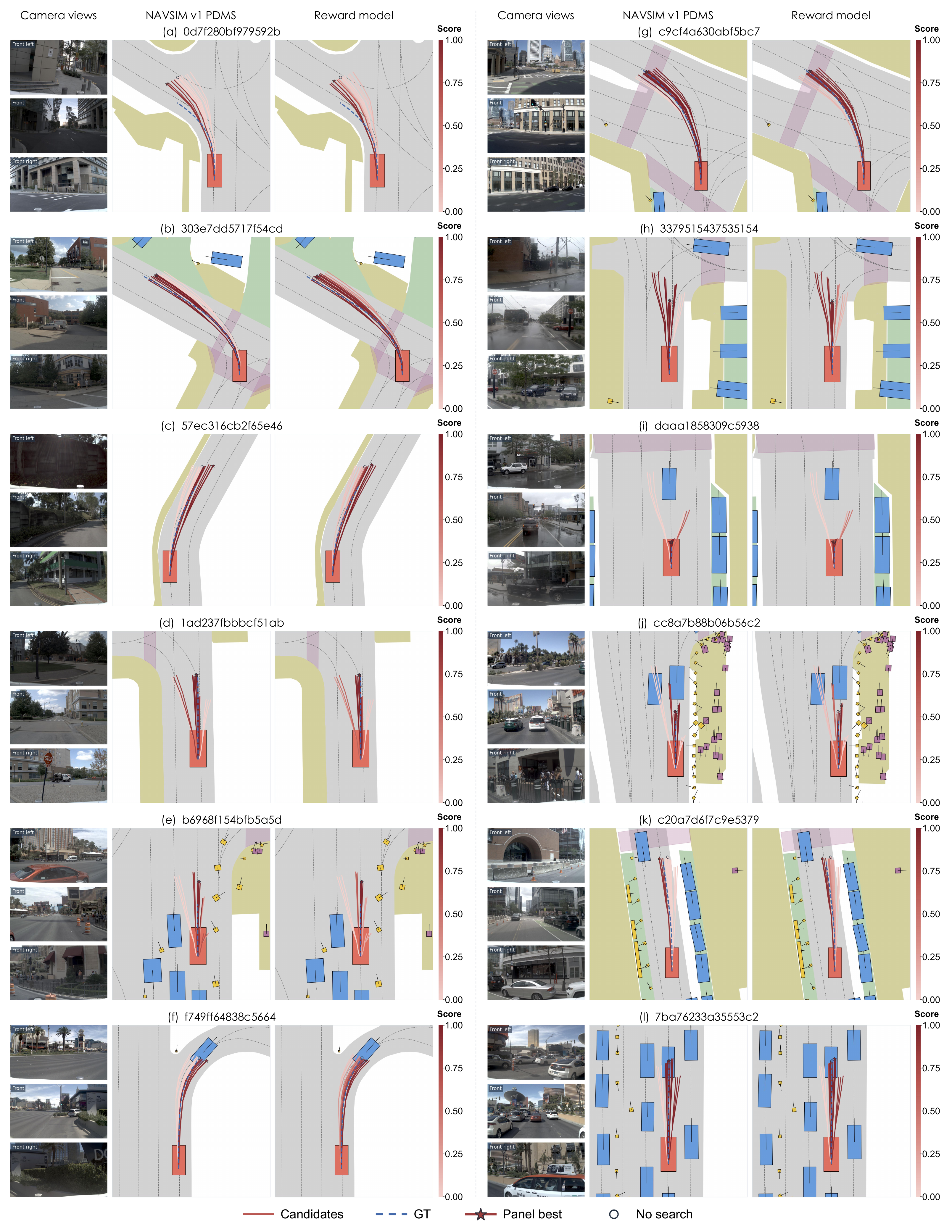}
  \caption[Additional reward candidate visualizations]{%
    \textbf{Additional reward candidate visualizations.}
    Each scene shows camera views and candidate trajectories colored by reference
    NAVSIM v1 PDMS (middle) or learned reward (right).
    Darker red indicates higher scores on a shared $[0,1]$ scale.
    Blue dashed lines denote recorded trajectories (GT); thick starred curves
    mark each panel's highest-scoring candidate (Panel best), and circles mark
    the policy output without TTO (No search).}
  \label{fig:additional_reward_candidates}
\end{figure*}

\paragraph{Additional reward candidate visualizations.}
\Cref{fig:additional_reward_candidates} presents twelve additional \textit{navtest} scenes
of reward-guided candidate selection, complementing \cref{fig:planning_reward}.
Each scene shows the same candidate trajectories colored by reference
NAVSIM v1 PDMS and predicted reward scores.

\begin{figure*}[p]
  \centering
  \includegraphics[width=\textwidth,height=0.85\textheight,keepaspectratio]{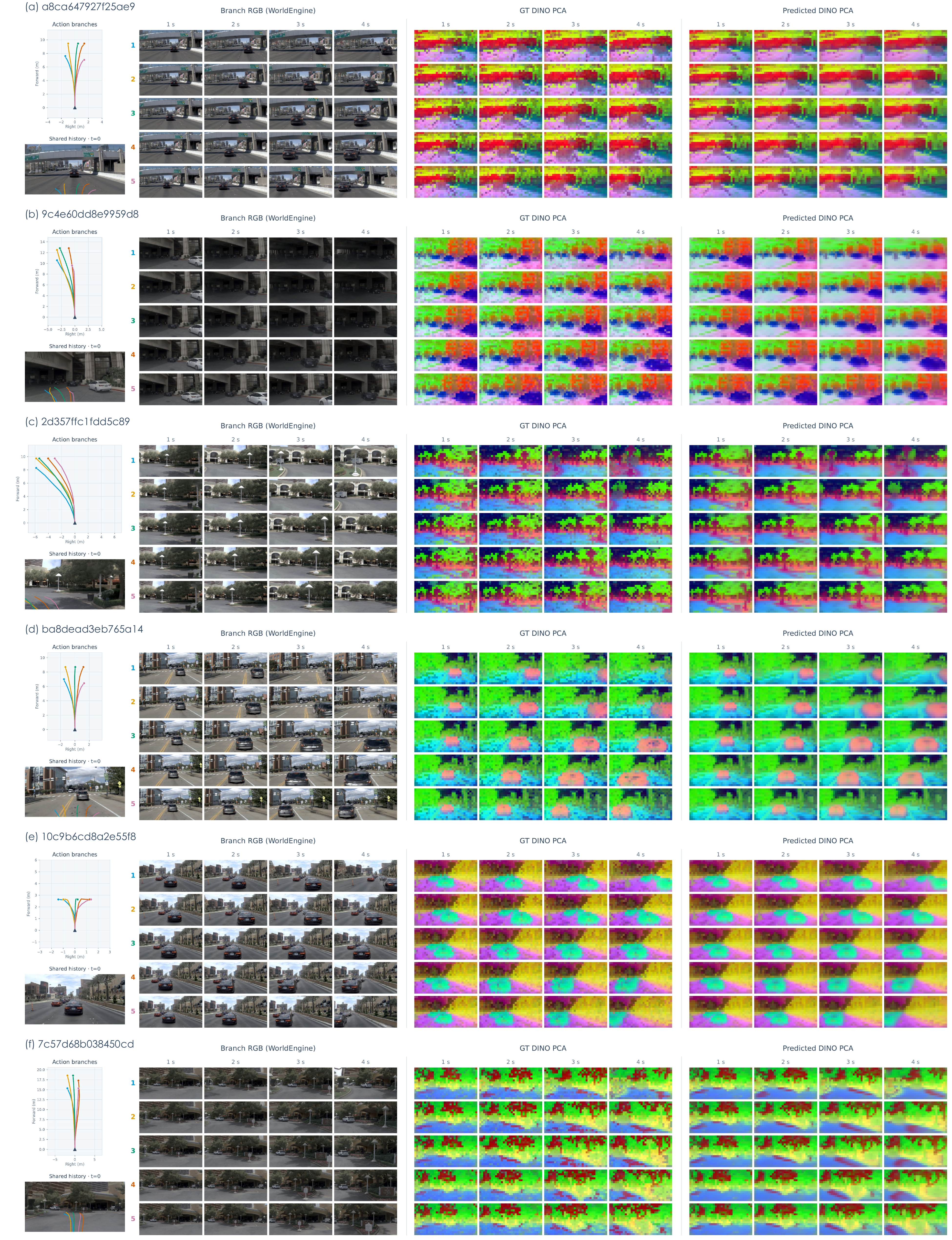}
  \caption[Action controllability visualizations]{%
    \textbf{Action controllability on \textit{navtest}.}
    Each scene shows five ego trajectories and their shared initial view (left),
    followed by World Engine reference images, reference DINO features (GT), and predicted DINO features at 1, 2, 3, and 4\,s.
    Predictions use the shared observed history and each branch's actions without future-image input.
    Within each scene, all branches, timestamps, and reference/predicted features share one PCA projection and color range.}
  \label{fig:supp_action_controllability}
\end{figure*}

\paragraph{Action controllability.}
\Cref{fig:supp_action_controllability} shows six \textit{navtest} scenes, each with five different future ego-action sequences conditioned on the same observed history.
We compare 4\,s free rollouts of front-camera DINO features with features extracted from the corresponding World Engine reference images.
Across these held-out environments, different ego actions produce distinct changes in the predicted scene, demonstrating the model's action controllability.

\paragraph{HUGSIM evaluation videos.}
Eight HUGSIM evaluation videos are provided separately, each comparing
closed-loop driving with and without TTO.

\section{Limitations and Future Work}
\label{app:limitations}

\paragraph{Scene-specific data mining.}
\datasetname{} samples a fixed budget of five branches per scene, regardless of scene complexity.
Scenes with denser traffic interactions or a wider range of plausible ego behaviors could receive larger budgets, with sampling steered toward more diverse maneuvers.

\paragraph{Visual representations and reward ambiguity.}
Both the world model and the reward model build on frozen DINOv2 features. Other pretrained encoders could replace them without changing the framework, and comparing them is left to future work.
The reward model infers BEV geometry from image features, so it can misestimate safety scores when a violation depends on geometric detail that is hard to recover from images alone.
Depth or LiDAR inputs could make this geometry more precise and improve reward prediction.

\paragraph{RL training.}
Model-based RL in \methodname{} uses a fixed budget of 12{,}000 optimizer steps.
Whether longer training or larger rollout budgets bring further gains, and at what compute cost, remains open.

\clearpage
\clearpage
\clearpage

\clearpage

\clearpage

\clearpage

\clearpage

\end{document}